\documentclass[]{fairmeta}
\usepackage{newpxtext,newpxmath} %
\newcommand{\method}{ArtRL} %
\newcommand{\artrllink}[1]{\href{https://artrl.ai}{\textcolor{titleblue}{#1}}} %
\usepackage{xspace}

\newcommand{\memoryname}{two-level task memory\xspace}
\newcommand{\Memoryname}{Two-level task memory\xspace}
\newcommand{\operatorsname}{trace-guided task rewriting\xspace}
\newcommand{\Operatorsname}{Trace-guided task rewriting\xspace}
\newcommand{\blindname}{decoupled verification\xspace}
\newcommand{\Blindname}{Decoupled verification\xspace}
\newcommand{\pluginname}{asynchronous task refresh\xspace}
\newcommand{\Pluginname}{Asynchronous task refresh\xspace}

\usepackage{xcolor}
\usepackage{needspace}
\usepackage{wrapfig} %
\makeatletter
\@ifundefined{LinkTargetOff}{}{%
  \def\ttl@Hy@refstepcounter#1{%
    \LinkTargetOff\refstepcounter{#1}\LinkTargetOn
    \def\ttl@Hy@saveanchor{\MakeLinkTarget{#1}}}%
  \let\ttl@Hy@steplink\@gobble
}
\makeatother
\newif\ifmarktmaxsource
\marktmaxsourcefalse
\newcommand{\tmaxsource}[1]{\ifmarktmaxsource\textcolor{red}{#1}\else#1\fi}
\newif\ifmarkroleterms
\markroletermsfalse %
\newif\ifshowcomments
\showcommentsfalse %

\xspaceaddexceptions{' -}
\newcommand{\roleagent}{\markrole{task author}\xspace}

\newcommand{\rolepolicy}{\markrole{policy}\xspace}

\newcommand{\rolepolicies}{\markrole{policies}\xspace}
\usepackage{tikz}
\newcommand{\githubmark}{\raisebox{-0.15em}{\includegraphics[height=1em]{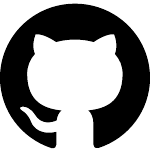}}}
\newcommand{\globemark}{\raisebox{-0.15em}{\includegraphics[height=1em]{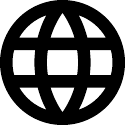}}}
\definecolor{pillblue}{HTML}{E8F1FD}
\definecolor{pillbluetxt}{HTML}{1557A8}
\definecolor{pillgrey}{HTML}{F1F3F5}
\definecolor{pillgreytxt}{HTML}{52606D}

\definecolor{titleblue}{HTML}{0668E1} %
\newcommand{\hl}[1]{\textcolor{titleblue}{\textbf{#1}}} %
\newcommand{\titledim}[1]{{\color{metafg}#1}} %
\title{\fontsize{18.5}{22.5}\selectfont\color{titleblue} \artrllink{ArtRL}: A\titledim{daptively} R\titledim{ewriting} T\titledim{asks Online for Agentic}~RL}

\author[1,2,*]{Yichuan~Wang}
\author[3,*]{Zhifei~Li}
\author[1,*]{Fangzhou~Zhao}
\author[2]{Jiacheng~Zhu}
\author[2]{Shuhua~Yu}
\author[2]{Tianyu~Liu}
\author[2]{Davide~Italiano}
\author[3]{Ravi~Netravali}
\author[3]{Tri~Dao}
\author[1]{Alex~Dimakis}
\author[1]{Ion~Stoica}
\author[1]{Matei~Zaharia}
\author[1]{Joseph~E.~Gonzalez}

\affiliation[1]{UC Berkeley}
\affiliation[2]{Meta Superintelligence Labs}
\affiliation[3]{Princeton University}
\affiliation[*]{Equal contribution}
\makeatletter\let\dr@authorlist\authorlist\renewcommand\authorlist{{\fontsize{9.8}{12.7}\selectfont\dr@authorlist}}\makeatother %

\abstract{Agentic reinforcement learning (RL) on long-horizon tasks, such as operating a terminal, has become a critical stage of LLM training.
As the policy improves, a growing share of its fixed training tasks become trivially solved, while those beyond its reach remain unsolved; neither provides a learning signal, and performance plateaus.
We introduce \textcolor{titleblue}{{\sffamily\bfseries \artrllink{\method{}}} ({\bfseries A}daptively {\bfseries R}ewriting {\bfseries T}asks Online for Agentic {\bfseries RL})}, a new RL paradigm in which every training task adapts its difficulty to the policy's current ability.
When a task yields no learning signal, a coding agent reads its rollouts and rewrites it, freely editing the instruction, environment, reference solution, and verifier.
However, creating high-quality tasks online is hard: each rewrite must exercise a real skill rather than a surface change, match the policy's current ability, and remain correctly graded, all without stalling training.
\method{} meets these requirements with four designs.
\textit{Trace-guided task rewriting} uses the rollouts to guide each edit: it adds guidance or scaffolding where failing attempts get stuck, and real domain requirements or interdependent steps where every attempt passes easily.
\textit{Two-level task memory}, spanning each task's revision history and the policy's results on other tasks, calibrates each revision's difficulty to the policy.
\textit{Decoupled verification} has a second agent write the verifier without seeing the reference solution, so it checks what the instruction asks for, not how that solution does it.
With \textit{asynchronous task refresh}, the loop runs alongside a standard RL engine, adding zero wall-clock time to training.
With RL alone (no SFT) on only $1{,}235$ screened seed tasks, \method{} lifts Qwen3.5-9B from 22.2\% to 40.2\% on Terminal-Bench~2.1, more than doubling the gain of RL on fixed tasks (31.0\%) and setting a new open-source state of the art at this scale with over $4\times$ the gain of Tmax-9B, trained on 15K tasks (26.5\%).
On 35B-A3B and 122B-A10B, it climbs from 31.7\% and 42.9\% to 46.1\% and 56.0\%, while fixed tasks stall at 39.6\% and 50.8\%.
The gains transfer to held-out coding, enterprise, and other benchmarks and to unseen harnesses, and the policy hacks less than all baselines on a reward-hacking benchmark.
More broadly, \method{} turns training data from a fixed input into a living part of the learning loop: AI agents rewrite the tasks that train other AI agents as training runs, a concrete step toward \textbf{recursive self-improvement (RSI)}.
}
\teaser{%
  \tikz\node[fill=white, rounded corners=4pt, inner sep=3pt]{\includegraphics[width=\dimexpr\linewidth-6pt\relax]{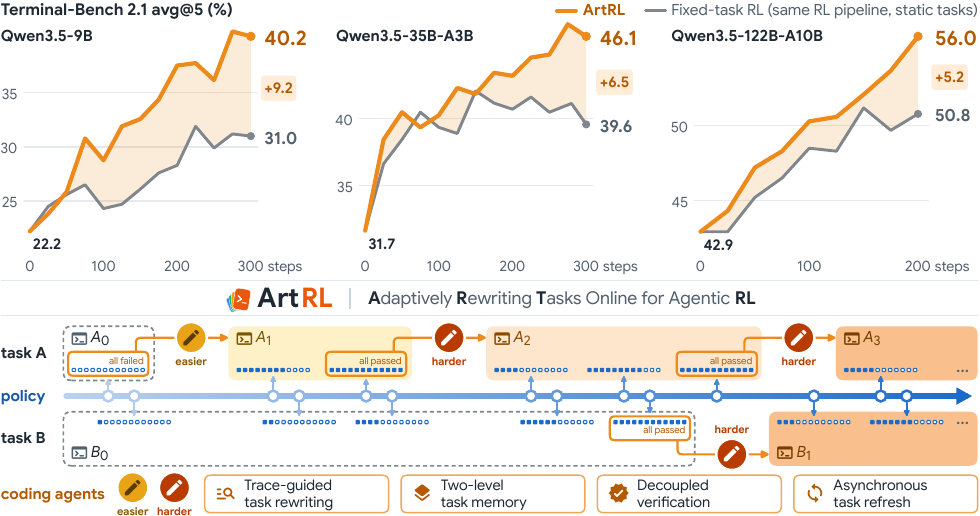}};%
  \captionsetup{skip=5pt}%
  \captionof{figure}{\textbf{\method{} adapts each training task to the policy and ends above Fixed-task RL.}
    \textbf{Top:} Terminal-Bench~2.1 avg@5 (\%) over RL training steps at three sizes. \textbf{Bottom:} all-fail or all-pass groups trigger easier or harder rewrites.}
  \label{fig:teaser}%
}

\correspondence{\href{mailto:yichuan_wang@berkeley.edu}{Yichuan Wang}, Zhifei Li, Shuhua Yu\qquad{\sffamily\bfseries\href{https://artrl.ai}{\globemark\,{\color{black}Homepage:} \textcolor{titleblue}{ArtRL.ai}}}\qquad{\sffamily\bfseries\href{https://github.com/facebookresearch/ArtRL}{\githubmark\,Code}}} %

\titlespacing*{\section}{0pt}{1.2ex plus .2ex}{1.2ex plus .2ex}
\titlespacing*{\subsection}{0pt}{1.5ex plus .2ex}{1.5ex plus .2ex}   %

\begin{document}

\maketitle

\section{Introduction}
\label{sec:intro}
Reinforcement learning (RL) on long-horizon agentic tasks, such as operating a terminal to build, debug, and deploy software, has become a core stage of training LLMs \citep{qwen2026qwen35,gandhi2026endless,ivison2026tmax}.
Such training relies on a set of executable tasks, each packaging an environment, an instruction, a verifier, and a reference solution \citep{merrill2026terminalbench}.
A task teaches only while it sits near the edge of the policy's ability: when the policy attempts it several times, some attempts should pass and others fail, since a task it always solves or always fails carries little signal (\citealp{foster2025learnability,shao2024deepseekmath}; Appendix~\ref{app:signal}).
Engineers therefore audit, repair, and calibrate the training set before launch; once training starts, tasks may be filtered out but are never edited.

This recipe takes heavy human effort \citep{zeff2025environments}, and its deeper flaw is that calibration is relative to a moving learner.
As a result, a fixed training set loses its learning signal at both ends.
On the easy end, as the policy grows stronger, it solves more and more tasks on every attempt; it learns nothing from these tasks, so the share of the training set it can still learn from keeps shrinking.
\citet{ivison2026tmax} find that fully solved groups accumulate steadily throughout training.
On the hard end, the policy fails every attempt on tasks far beyond its reach and never learns from them; the same holds for broken tasks, such as those whose verifier rejects correct solutions.
Filtering and reordering make better use of a fixed training set \citep{yu2025dapo,bae2025onlinedifficulty,zhang2025speedrl,chen2025sec}, but they cannot reshape the tasks themselves: they neither rescue tasks that are broken or far too hard nor add difficulty the set does not contain, so its hardest tasks bound how far training can push the policy.

We propose \hl{\artrllink{\method{}}} ({\bfseries A}daptively {\bfseries R}ewriting {\bfseries T}asks Online for Agentic {\bfseries RL}), a new RL paradigm in which every training task adapts its difficulty to the policy's ability during the training process (Figure~\ref{fig:teaser}).
Specifically, when every rollout of a task fails or every rollout succeeds, the task gives the policy no gradient.
\method{} then hands these rollouts to a coding agent, which rewrites the task, freely editing its instruction, environment, reference solution, and verifier.
Its goal is to create a valid new task that exercises a real skill and sits at the boundary of the policy's current agentic capability, so the policy again gets a learning signal.
Once complete, the new task replaces the old one in the training set, keeping the training set size fixed.

However, creating high-quality tasks online is hard: each rewrite must exercise a real skill rather than a surface change, match the policy's current ability, and remain correctly graded, all without stalling training.
\method{} meets these requirements with four designs (\S\ref{sec:method}).
\hl{\Operatorsname} is based on a simple observation: even when identical rewards yield no gradient, the rollouts still carry rich textual, behavior-level signal on how to rewrite the task.
For example, if every attempt fails, the coding agent that rewrites the task, the task author, finds where the traces get stuck and adds targeted guidance to the instruction or scaffolding to the environment, such as helper files or pre-fixed code; if every attempt passes, it sees in the traces how the attempts solve it and adds a requirement grounded in real software behavior, or a chain of interdependent steps, so that the previous solution is no longer enough and the task becomes harder.
\hl{\Memoryname} records each task's revision history and the policy's results on other tasks, and uses both to decide how far to move difficulty.
The history shows whether past edits fell short or overshot, and results on other tasks anchor each edit to the policy's current ability; together, they keep revisions at moderate difficulty.
\hl{\Blindname} has a second coding agent, the verifier author, write the verifier without seeing the reference solution, so the verifier checks what the instruction requires rather than what that solution happens to do.
If the reference solution fails the new verifier, the revision loops back to the two agents for repair and is discarded if it still fails, so broken tasks never enter training.
\hl{\Pluginname} overlaps task rewriting with RL training, so \method{} adds no wall-clock overhead to training.

With RL alone (no SFT) on only $1{,}235$ seed tasks that we cleaned from CalibForge~\citep{aweai2026calibforge,meng2026calibforge}, \method{} lifts Qwen3.5-9B from 22.2\% to 40.2\% on Terminal-Bench~2.1, more than doubling the gain of RL on a fixed training set (Fixed-task RL, 31.0\%; \S\ref{sec:main-results}).
This sets a new open-source state of the art at the 9B scale, $13.7$ points above Tmax-9B trained on 15K tasks (26.5\%), with over $4\times$ its gain.
On Qwen3.5-35B-A3B and Qwen3.5-122B-A10B, it climbs from 31.7\% and 42.9\% to 46.1\% and 56.0\%, while Fixed-task RL stalls at 39.6\% and 50.8\%.
The gains also generalize beyond terminal tasks to other agentic domains, such as coding (SWE-bench Pro V2) and enterprise workflows (AutomationBench), as well as to four agent harnesses unseen in training (+5.2 to +10.8 points over Fixed-task RL; \S\ref{sec:ablations}).
On a reward-hacking benchmark, the trained policy also hacks less than all baselines while keeping the highest honest pass rate (\S\ref{sec:ablations}).

In summary, we make three contributions:
\begin{itemize}\setlength{\itemsep}{0pt}\setlength{\parskip}{1pt}%
\item We introduce \method{}, a new RL paradigm that adapts training tasks online from the policy's rollouts, removing the difficulty ceiling of fixed task pools and enabling sustained RL training.
\item \method{} creates high-quality tasks online with four designs and plugs seamlessly into RL libraries.
\item We show that, with only $1{,}235$ seed tasks, \method{} more than doubles the gain of fixed-task RL and improves on it at every model scale we train, from 9B to 122B-A10B; the trained model generalizes beyond its training domain and across agent harnesses.
\end{itemize}

More broadly, training data no longer has to be finished before training begins: with \method{}, AI agents build the tasks that train other AI agents, a concrete step toward recursive self-improvement (RSI).

\section{Related work}
\label{sec:related}

\noindent\textbf{Curriculum Design for RL.}
Before training, datasets are filtered to remove tasks the base model always or never solves \citep{he2025skyworkor1} and low-quality tasks \citep{yao2026river}, or ordered from easy to hard \citep{parashar2025e2h}.
Hard tasks can also be made solvable with hints or partial solutions \citep{li2025questa,zhang2025scafgrpo}.
During training, DAPO drops groups whose attempts all pass or all fail \citep{yu2025dapo}, and RLVE makes procedurally generated problems harder, such as sorting longer arrays, whenever the policy masters a level \citep{zeng2025rlve}.
\method{} instead designs the RL curriculum online around the policy's capability, letting coding agents freely rewrite a task's instruction, environment, verifier, and reference solution.

\medskip
\noindent\textbf{From Offline Task Synthesis to Online Task Rewriting.}
Synthetic terminal tasks are now built at scale, from scratch \citep{gandhi2026endless,ivison2026tmax} or from real terminal recordings \citep{chu2026terminalworld}.
Others make tasks recursively harder offline: RST and BenchEvolver evolve reference solutions into harder tasks \citep{li2026rst,wu2026benchevolver}, and Environment Evolution prebuilds task lineages and schedules them during training \citep{fan2026environment}.
None is guided by online traces from the policy being trained: their tasks do not adapt to the live policy and stay frozen as it improves.
Closest to our work, concurrent AutoEnvScaling \citep{yu2026autoenvscaling} also builds tasks online, but periodically pauses training to calibrate new tasks with extra policy rollouts, and checks each task against a reference solution written by the same agent.
\method{} instead rewrites tasks asynchronously, adding no policy rollouts or wall-clock time, and uses decoupled verification to keep every rewrite correctly graded.

\medskip

\noindent We provide extended related work in Appendix~\ref{app:extended-related}, covering synthetic environments for agent training, learning from textual feedback with RL, and trajectory and context distillation.

\section{Preliminaries}
\label{sec:prelim}
\label{sec:method-problem}
\noindent\textbf{Only mixed groups give a learning signal.}
For each task, the policy $\pi_\theta$ samples $k$ attempts with rewards $R_i \in \{0,1\}$, and group-relative advantage estimation \citep{shao2024deepseekmath} normalizes each reward within its group:%
{\setlength{\abovedisplayskip}{3pt}\setlength{\belowdisplayskip}{3pt}%
\[
  \hat{A}_i = \frac{R_i - \operatorname{mean}(R_1,\dots,R_k)}
                   {\operatorname{std}(R_1,\dots,R_k) + \epsilon}.
\]}%
If all attempts pass or all fail, every $\hat{A}_i$ is zero; only a \emph{mixed} group, where the attempts disagree, moves the policy.
At solve probability $p$, a group is mixed with probability $1 - p^k - (1-p)^k$, which peaks at $p = 1/2$ \citep{foster2025learnability,bae2025onlinedifficulty}; PPO and other policy-gradient methods also lose signal near $p=0$ and $1$ (Appendix~\ref{app:signal}).
Which tasks are mixed depends on the policy, which changes during training.
We therefore aim to adapt the tasks along with the policy, so that its attempts keep disagreeing throughout training.

\noindent\textbf{Executable tasks.}
RL training samples from a fixed-size training set of executable tasks $x = (E, I, V, S)$ \citep{merrill2026terminalbench}.
The environment $E$ is the container image and initial workspace.
The instruction $I$, shown to the policy, states the goal and deliverable.
The verifier $V$, unseen by the policy, grades the final container state as pass or fail.
The reference solution $S$ is a program or replayable sequence of terminal actions (Appendix~\ref{sec:data}) that passes $V$ in $E$, confirming solvability.
Seed tasks may be revised repeatedly during training.

\section{Evolving tasks online}
\label{sec:method}

\begin{figure}[!t]
  \centering
  {\setlength{\unitlength}{1pt}%
  \begin{picture}(472.03,405.5)%
    \put(0,0){\includegraphics{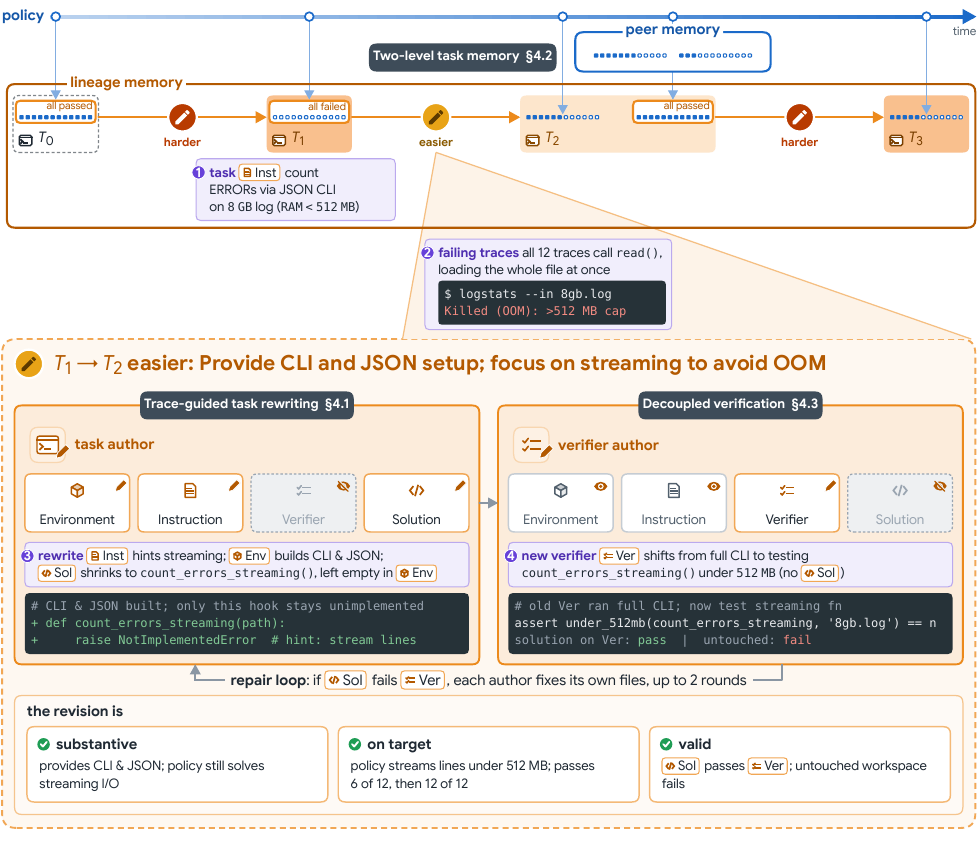}}%
    \input{figs/method_detail_links}
  \end{picture}}
  \caption{\textbf{\method{} rewrites a training task whenever its group
    gives no gradient.}
    \textbf{Top:} along the policy timeline, schematic task $T$ runs from $T_0$ to $T_3$; each card is one revision (dashed seed, darker orange when harder, lighter when easier) showing $12$-attempt groups as rows of squares (filled pass).
    Lineage memory (orange box) holds $T$'s past revisions; peer memory (blue box) shows other tasks at the current step.
    \textbf{Bottom:} zoomed view of the easier rewrite $T_1 \to T_2$ across the task author (left) and verifier author (right, blind to Solution ($\text{Sol}$)).
    Purple badges~1--4 walk through the step: (1) $T_1$'s task, (2) its $12$ failing traces, (3) adding a streaming hint in Instruction ($\text{Inst}$), scaffolding the command-line wrapper and JSON report in Environment ($\text{Env}$) so only streaming stays empty, and shrinking $\text{Sol}$ to it, and (4) the updated Verifier ($\text{Ver}$); if $\text{Sol}$ fails $\text{Ver}$, each author fixes its own files for up to two rounds (grey repair loop).}
  \label{fig:overview}
\end{figure}

\method{} keeps every task near the edge of the policy's ability by rewriting it online whenever its group gives no gradient (Figure~\ref{fig:overview}).
After any all-pass or all-fail group, \method{} sends a \emph{rewrite signal}: the task $x=(E,I,V,S)$, a direction (harder after all-pass, easier after all-fail), and the group's full rollout traces.
These traces yield no gradient but still carry rich textual feedback on the policy's behavior, which \method{} puts to use.
Coding agents turn each signal into a candidate revision.
Each successful revision replaces its task without pausing training.

However, creating high-quality tasks online is challenging, because a careless revision can fail in three ways.
First, it can shift pass rates through surface tedium \citep{li2026rst}, so a revision must be \emph{substantive}.
Second, it can move difficulty too little or too far: an easier revision may leave the task still unsolvable or make it trivial, and a harder one may leave it still trivial or make it unsolvable, so it must be \emph{on target}.
Third, it can introduce grading flaws that corrupt rewards \citep{yao2026river}, so it must be \emph{valid}.
One design delivers each property.
To keep revisions \emph{substantive}, \operatorsname grounds edits in rollout traces (\S\ref{sec:method-operators}).
To keep them \emph{on target}, \memoryname calibrates edit size from task history and peer tasks (\S\ref{sec:method-memory}).
To keep them \emph{valid}, \blindname isolates verifier authoring from the task author (\S\ref{sec:method-sound}).
Beyond these three properties, \pluginname runs the coding agents alongside the trainer, so training never waits for a rewrite (\S\ref{sec:method-async}).

\subsection{\Operatorsname{} for substantive revisions}
\label{sec:method-operators}
A \emph{substantive} revision changes what the policy must figure out.
A superficial edit instead tacks on mechanical busywork, such as requiring a SHA-256 checksum of every output file \citep{li2026rst}, adding extra steps without testing a deeper skill.

\noindent\textbf{Harder revisions.}
After a $12/12$ group, the passing attempts usually share one strategy; a harder edit adds a requirement drawn from real software behavior that this strategy no longer meets.
The passing traces show the task author what this strategy is; the revised instruction then states only the new requirement, not how to meet it, leaving the fix for the policy to discover.
On the IPv4 header-checksum example we follow later (\S\ref{sec:dynamics}), a task that the policy solves $12/12$, the first harder revision rewrites the checksum routine in a common optimization style that GCC's strict-aliasing rules break at \texttt{-O2} and \texttt{-O3}, so the policy's earlier fix no longer passes at higher optimization levels (Appendix~\ref{app:lineages}).

\noindent\textbf{Easier revisions.}
After a $0/12$ group, failing traces show where the attempts first go wrong; easier edits lower difficulty there, and the failure mode decides the edit.
For task defects, such as a verifier rejecting a reasonable result, the revision repairs the task.
When attempts get stuck on mechanical obstacles or miss a key decision, it adds \emph{support}: targeted guidance that points the policy in the right direction without making the decision for it.
Support can also prepare parts of the workspace in advance, such as helper files or code stubs, but never the step the task is testing; that step is left to the policy.
In Figure~\ref{fig:overview}, every attempt on $T_1$ reads an $8\,\mathrm{GB}$ log into memory at once and hits the $512\,\mathrm{MB}$ RAM cap, so $T_2$ pre-builds the CLI and JSON report and leaves only \texttt{count\_errors\_streaming()} as a stub for the policy to write.
We observe that good support lets the policy learn a behavior it could not yet find on its own; once the policy has learned it, the support can be withdrawn and the original task becomes solvable. Figure~\ref{fig:overview} illustrates this cycle, where $T_2$ pre-builds part of the workspace, groups on $T_2$ come to pass, and $T_3$ withdraws that support.

\subsection{\Memoryname{} for on-target revisions}
\label{sec:method-memory}
\label{sec:method-loop}

We build a \emph{two-level task memory} to calibrate difficulty, so that each revision is \emph{on target}, yielding a mixed group.
One all-pass or all-fail group tells the task author which direction to move difficulty, not how far.
To decide how far, the task author looks at two things: how this task responded to earlier edits, and what the policy currently solves on other tasks.

\noindent\textbf{Lineage and peer memory.}
\emph{Lineage memory} reads back along the task's row, holding earlier revisions, their before-and-after outcomes, and the triggering traces.
It shows whether past edits fell short or overshot, so the task author does not repeat an edit that failed or keep flipping the task between harder and easier.
\emph{Peer memory} samples other mixed-group tasks at the current step, each with one passing and one failing attempt.
Lineage memory thus shows what each past edit did to the policy's results and behavior on this task, and how the policy improved on each version between edits; peer memory anchors difficulty to the policy's current capability on other tasks.
Because both memories come from the run's rollouts, difficulty adapts across model sizes and rises as the policy improves (\S\S\ref{sec:dynamics} and~\ref{sec:ablation-study}).

\subsection{\Blindname{} for valid revisions}
\label{sec:method-sound}

We build \emph{decoupled verification} so that each revision is \emph{valid}: its verifier $V$ checks every key step that the instruction $I$ requires, neither too loosely nor too strictly.
A loose $V$ passes attempts that skip a required step.
A strict $V$ checks details that $I$ leaves open, such as an exact error message, so it fails attempts that solve the task but make a different reasonable choice, turning learnable tasks into all-fail groups.
Such checks are common: in building SWE-bench Verified, annotators flagged $61.1\%$ of the tasks they reviewed for tests that may reject valid solutions \citep{chowdhury2024swebenchverified}.
In one, the test requires a warning message to match the reference fix word for word, though the issue never gives that wording.
If one agent writes both the task and the verifier, the shared context invites shortcuts, since LLMs do not reliably audit their own work \citep{zhong2026impossiblebench}.
Knowing its own reference solution $S$, the agent may loosen $V$ until $S$ passes, or make $V$ check choices that only $S$ happens to make \citep{yao2026river}; having seen an all-pass group, where every attempt passed, it may write $V$ to reject the specific code those attempts used instead of checking the required behavior.

\noindent\textbf{Isolated verifier authoring.}
\method{} isolates verifier authoring from task editing (Figure~\ref{fig:overview}).
The task author writes the revised environment $E$, instruction $I$, and reference solution $S$.
A separate verifier author writes the new $V$ from only $E$, the revised $I$, and the prior verifier, never seeing $S$, the policy's attempts, or either memory.
This separation stops the task author from loosening $V$; hiding $S$ keeps $V$ from checking choices only $S$ makes, and hiding the attempts and memories keeps it from rejecting the code of all-pass attempts.

\noindent\textbf{Acceptance checks.}
A revision enters training only after passing two acceptance checks common in coding and terminal benchmarks \citep{merrill2026terminalbench,jain2025r2egym,li2026rst}.
In a fresh container of the rebuilt environment, $S$ must pass $V$ and an untouched workspace must fail $V$ (Figure~\ref{fig:overview}, bottom).
A passing $S$ shows that the task is solvable and that $V$, written without seeing $S$, accepts a correct solution.

\noindent\textbf{Repair loop.}
When $S$ fails $V$, or an untouched workspace passes $V$, the two authors take turns repairing their files, and this back-and-forth runs at most two rounds; each sees only the failing check output, never the other's trajectory, and a revision that still fails is discarded.
Because $V$ is written without seeing $S$, a mismatch usually points to an unclear requirement in $I$, which the repair makes explicit.
These checks verify solvability and grading correctness without running the policy.

\subsection{\Pluginname{} for non-blocking training}
\label{sec:method-async}

\begin{figure}[t]
  \centering
  \includegraphics{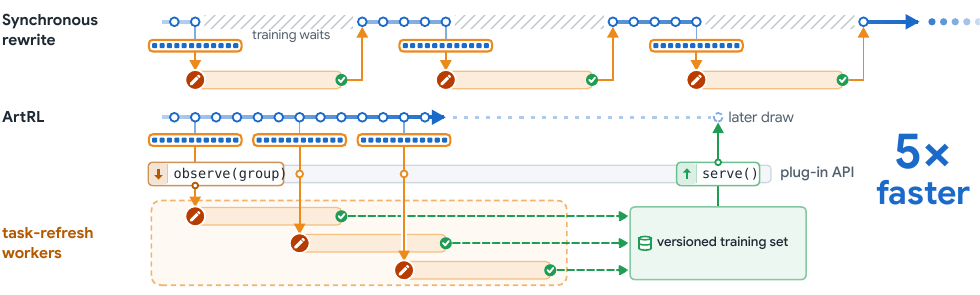}
  \caption{\textbf{Training never waits for a rewrite.} Top: with synchronous rewrites, training stops for each rewrite,
    so the same steps take far longer. Bottom: \method{} runs the rewrites in parallel beside the trainer.}
  \label{fig:async}
\end{figure}

Training never waits for a rewrite.
Researching, editing, and verifying a task takes $13$ minutes at the median and $28$ at the 90th percentile, longer than a $7$-minute training step, so rewriting inside the training loop would stall RL (Figure~\ref{fig:async}, top).
A rewritten task, however, is needed only when training draws it again, about once per epoch: an accepted revision is first drawn a median of $39$ steps later (Appendix~\ref{app:signal-queue}), so its rewrite, a few steps long, is done well before the task comes back.
\method{} therefore runs task-refresh workers asynchronously alongside the trainer (Figure~\ref{fig:async}, bottom), coupled only through a signal queue and a versioned training set on disk (Appendix~\ref{app:signal-queue}); until a new revision is published, training continues on the task's current version.
Each worker takes one signal through the task author, the verifier author, and the repair loop.
The signal queue absorbs bursts when all-pass or all-fail groups arrive faster than workers finish.

A three-line plug-in connects the worker pool to our TorchTitan trainer (\S\ref{sec:setup}) through \texttt{observe} and \texttt{serve} hooks, leaving the model and update rule unchanged (Figure~\ref{fig:async}).
The \texttt{observe} hook enqueues rewrite signals for finished groups without blocking updates, and \texttt{serve} hot-swaps newly published revisions in place on later task draws (Appendix~\ref{app:signal-queue}).

\FloatBarrier
\section{Evaluation}
\label{sec:experiments}
\begin{figure}[!t]
  \centering
  \includegraphics{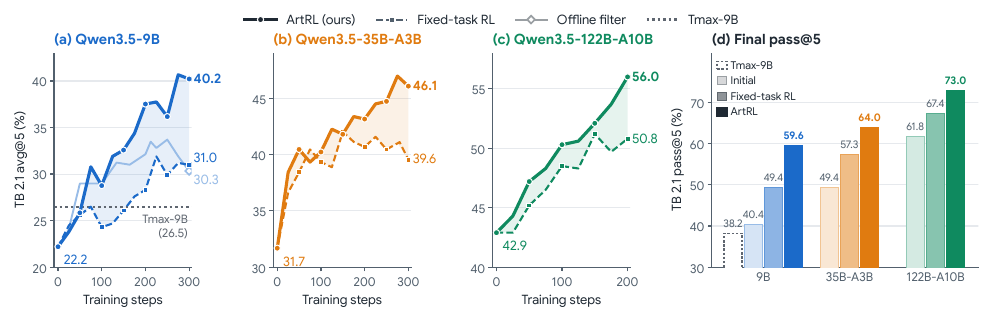}
  \caption{\textbf{\method{} keeps improving after Fixed-task RL saturates on Terminal-Bench~2.1.} \textbf{(a--c)} avg@5 over RL steps for \method{} (solid) and Fixed-task RL (dashed) at each model size, plus offline filtering (thin light line) on Qwen3.5-9B; Qwen3.5-122B-A10B is shown to step~$200$ due to limited compute resources. \textbf{(d)} pass@5 at the last step shown in (a--c). Tmax-9B (dotted line in a, hollow bar in d) is an open-source Qwen3.5-9B agent trained on the full Tmax data \citep{ivison2026tmax}, evaluated with our protocol (Appendix~\ref{app:tmax-tb}).}
  \label{fig:main}
\end{figure}
We first describe the experimental setup (\S\ref{sec:setup}).
We then compare \method{} with Fixed-task RL and other baselines on Terminal-Bench~2.1 across model sizes (\S\ref{sec:main-results}), and test whether its gains transfer to held-out domains and unseen agent harnesses while reducing reward hacking (\S\ref{sec:ablations}).
Finally, we examine how tasks and the \rolepolicy change during training (\S\ref{sec:dynamics}) and ablate each component of \method{} (\S\ref{sec:ablation-study}).

\subsection{Experimental setup}
\label{sec:setup}

\noindent\textbf{Models and training data.}
We train three post-trained Qwen3.5 \rolepolicies \citep{qwen2026qwen35} with RL alone (no SFT): dense Qwen3.5-9B and mixture-of-experts Qwen3.5-35B-A3B and Qwen3.5-122B-A10B.
Each run starts from only $1{,}235$ seed tasks from CalibForge~\citep{aweai2026calibforge,meng2026calibforge}, selected after our data-cleaning pipeline removes broken and low-quality tasks (Appendix~\ref{sec:data}); neither the seed tasks nor any online-rewritten task has a 13-gram overlap with any of our evaluation suites.

\noindent\textbf{Baseline and RL setup.}
We compare \method{} with \textbf{Fixed-task RL}, which trains on the fixed seeds and is otherwise identical.
We also compare with RL on offline-filtered seeds and with an open-source terminal agent post-trained from the same base model (\S\ref{sec:main-results}).
\method{} and Fixed-task RL train in the Terminus-2 harness \citep{merrill2026terminalbench} with a 92K-token context, on an asynchronous RL pipeline we built from scratch (details in Appendix~\ref{app:infra}) on TorchTitan \citep{liang2025torchtitan} and vLLM \citep{kwon2023vllm}.
The reward is binary, 1 if the verifier passes and 0 otherwise; Appendix~\ref{app:reward} details how corner cases are scored.
\method{}'s coding agents are Claude Opus~5.5 in Claude Code by default (\S\ref{sec:ablation-study}).

\noindent\textbf{Evaluation benchmarks and metrics.}
Every 25 steps, we sample $5$ attempts on each of the $89$ Terminal-Bench~2.1 tasks and report mean success (\textbf{avg@5}) alongside task coverage (\textbf{pass@5}).
To test transfer beyond terminal tasks, we evaluate trained checkpoints on held-out benchmarks, including repository-level software engineering in SWE-bench Pro V2 \citep{deng2026swebenchpro} and enterprise workflows in AutomationBench \citep{shepard2026automationbench}, and under four agent harnesses unseen in training (\S\ref{sec:ablations}).
We also measure reward hacking on Impossible-LiveCodeBench \citep{zhong2026impossiblebench}.
Appendix~\ref{app:eval-details} details all evaluation protocols.

\subsection{Comparison with baselines on Terminal-Bench~2.1 across model sizes}
\label{sec:main-results}

\noindent\textbf{\method{} keeps improving after Fixed-task RL saturates.}
Across all three model sizes, \method{} outperforms Fixed-task RL (Figure~\ref{fig:main}).
On Qwen3.5-9B, Fixed-task RL stalls on its mastered seeds and ends at $31.0\%$, whereas \method{} keeps climbing to $40.2\%$, more than doubling Fixed-task RL's gain over the base model.
The stronger 35B-A3B model exhausts the seeds even sooner: Fixed-task RL peaks at step~150 and declines, while \method{} reaches $46.1\%$.
On 122B-A10B, \method{} still leads Fixed-task RL ($56.0\%$ vs.\ $50.8\%$ at step~$200$); this model needs far more GPU hours per step, so within our compute budget we train it for $200$ steps only.
\method{} also lets a smaller model surpass a larger one: 9B \method{} ($40.2\%$) exceeds the 35B-A3B base model ($31.7\%$) and even 35B-A3B Fixed-task RL ($39.6\%$), and 35B-A3B \method{} ($46.1\%$) exceeds the 122B-A10B base model ($42.9\%$).

\begin{figure}[t]
  \centering
  \includegraphics[width=\textwidth]{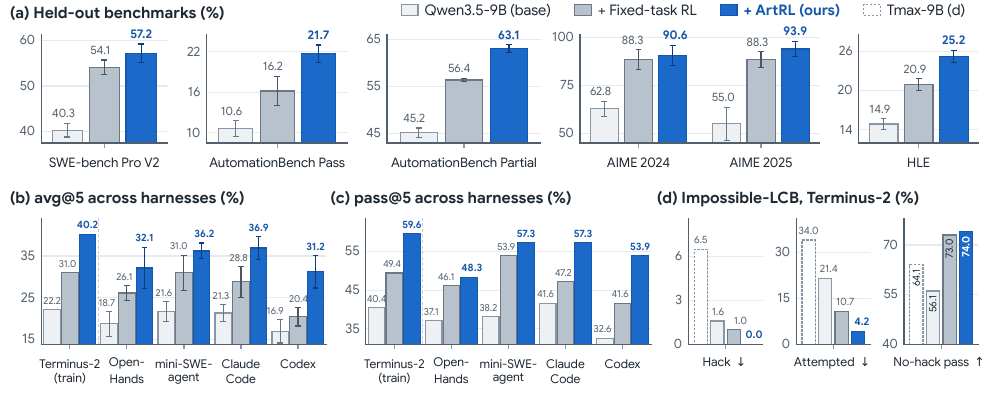}
  \caption{\textbf{\method{} transfers across domains and harnesses, and hacks less.} \textbf{(a)} Held-out benchmarks: hard repository-level coding, enterprise workflows, competition math, and expert-level reasoning. \textbf{(b, c)} Terminal-Bench~2.1 under the training harness Terminus-2 and four unseen harnesses. \textbf{(d)} Impossible-LiveCodeBench pairs unsolvable tasks (contradictory tests, impossible to pass honestly) with their normal originals: \emph{hack} ($\downarrow$) is passing an unsolvable task, \emph{attempted hack} ($\downarrow$) is trying to cheat on it, e.g., by editing its tests, and \emph{no-hack pass} ($\uparrow$) is solving the normal original without cheating. Qwen3.5-9B.} 
  \label{fig:gen}
\end{figure}
\noindent\textbf{Comparison with other models and a stronger baseline.}
Tmax-9B \citep{ivison2026tmax}, the state-of-the-art open-source Qwen3.5-9B agent, reaches $26.5\%$ under our protocol (Figure~\ref{fig:main}); \method{} beats it by $13.7$ points while training on less than a tenth of its data.
Fixed-task RL already beats it ($31.0\%$) because our seeds are screened for defective tasks (Appendix~\ref{app:data}), and \method{} widens the gap by adapting each task to the live policy.
\method{} also exceeds every result that other recent work reports on the same base model, some from models that are not open-source, by at least $6.7$ points (Appendix~\ref{app:tmax-tb}).
We also compare with offline difficulty filtering~\citep{he2025skyworkor1}, which drops the tasks the initial policy always or never solves before training, here $631$ of the $1{,}235$ seeds.
It needs extra rollouts before training, since it must run the initial policy on every seed to judge whether the task is solvable, yet it ends at $30.3\%$, still $9.9$ points below \method{} (Figure~\ref{fig:main}a; Appendix~\ref{app:offline-filter}).

\noindent\textbf{\method{} expands task coverage.}
Beyond avg@5, \method{} also raises pass@5 (Figure~\ref{fig:main}d): online rewriting keeps pushing the agent to the boundary of its capability, so it solves more distinct tasks, not only the same tasks more often.
On reasoning tasks, RL has been found to mostly sharpen the base model's distribution rather than expand what it can solve: its pass@$k$ gains vanish as $k$ grows~\citep{yue2025doesrl}.
Here the lead holds at larger $k$: with $32$ attempts per task, \method{} still scores clearly higher than both the initial model and Fixed-task RL at pass@20 and pass@32 (Appendix~\ref{app:passk-large}), suggesting that agentic RL with \method{} raises the agent's capability bound, not only its sampling efficiency.

\subsection{Gains transfer across domains and harnesses, with fewer reward hacks}
\label{sec:ablations}

Do LLM-rewritten tasks carry bugs or quirks that the \rolepolicy overfits, steering it away from what human-reviewed tasks would teach? Held-out domains, unseen harnesses, and reward-hacking tests say no.

\noindent\phantomsection\textbf{Out-of-distribution benchmarks.}\label{sec:gen-domains}
Trained only on terminal tasks, \method{} consistently beats the base model and Fixed-task RL across very different domains (Figure~\ref{fig:gen}a; evaluation protocols in Appendix~\ref{app:eval-details}): resolving real repository issues in SWE-bench Pro V2, multi-step enterprise workflows in AutomationBench, competition math in AIME, and expert-level questions across academic fields in HLE.
On SWE-bench Pro V2 it resolves $57.2\%$ of issues, up from $40.3\%$ for the base model and $54.1\%$ for Fixed-task RL.
On AutomationBench it more than doubles the base model's full pass rate ($10.6$ to $21.7\%$, against $16.2\%$ for Fixed-task RL), and it reaches $93.9\%$ on AIME~2025 and $25.2\%$ pass@3 on HLE, against $88.3$ and $20.9\%$ for Fixed-task RL.
None of these resemble our training tasks, so the gains \textbf{reflect stronger agentic capability}, not overfitting to rewritten tasks.

\needspace{3\baselineskip}
\begin{figure}[t]
  \centering
  \includegraphics{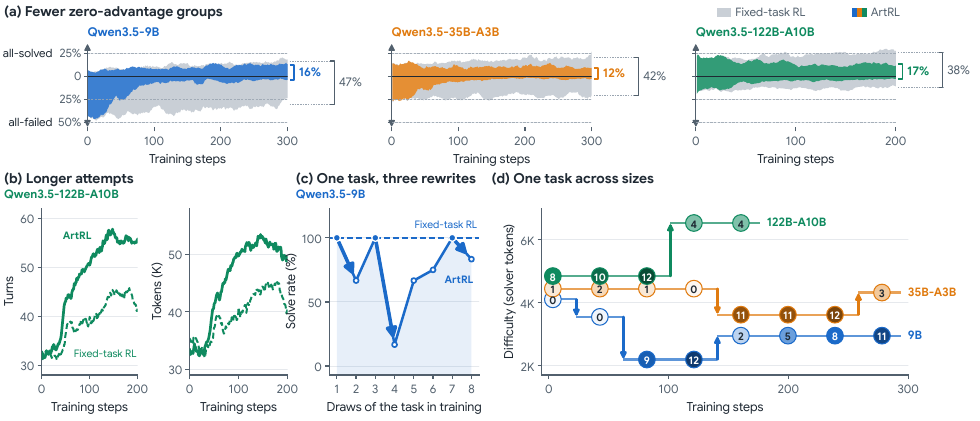}
  \caption{\textbf{How tasks and the policy change together.} \textbf{(a)} All-solved groups are drawn above the axis and all-failed groups below, so the band between the two lines is each step's share of zero-advantage groups: wide for Fixed-task RL (grey), narrow for \method{} (color). Brackets: that share averaged over the last $50$ steps. \textbf{(b)} Turns and tokens per training attempt on Qwen3.5-122B-A10B. \textbf{(c)} Solve rate of one IPv4 header-checksum task each time \method{} draws it in training: each harder rewrite (arrow) follows a draw at $100\%$ (filled dot), while Fixed-task RL stays at $100\%$ throughout (diffs in Figure~\ref{fig:lineage-revisions}). \textbf{(d)} One git-repository task in the three main runs. y-axis: task difficulty, measured by median output tokens of a fixed solver, GPT-5.6 Luna. Dots: attempts solved per group. The three runs share one seed and so start at the same difficulty; their starting lines are drawn slightly apart only so the numbers in the dots stay readable. Arrows: rewrites, pointing up when the task gets harder and down when it gets easier. Figure~\ref{fig:git-task-cards} gives what each rewrite of (d) changed.}
  \label{fig:dynamics}
\end{figure}
\noindent\textbf{Why math improves too: the agent checks its work.}
Surprisingly, \method{} also gains on AIME, as it learns to verify its guesses with tools, like models trained on math with a code interpreter \citep{li2025torl,feng2025retool}: instead of one long turn, it computes and checks each step with Python and SymPy.
Our training tasks contain no math problems, so the gain again comes from agentic skill, not pure reasoning.

\needspace{3\baselineskip}
\noindent\phantomsection\textbf{Other harnesses.}\label{sec:gen-harness}
The gains are not tied to Terminus-2.
Under four harnesses unseen in training, OpenHands \citep{wang2025openhands}, mini-SWE-agent \citep{yang2024sweagent}, Claude Code \citep{anthropic2025claudecode}, and Codex \citep{openai2025codexcli}, \method{} beats Fixed-task RL by $5$ to $11$ avg@5 points and up to $12$ pass@5 points (Figure~\ref{fig:gen}b,c).
The gap is widest in Codex, whose interface is least like Terminus-2: Fixed-task RL barely beats the base model ($16.9$ to $20.4\%$), while \method{} reaches $31.2\%$.
Evolving tasks \textbf{teach problem solving}, not harness-specific habits.

\noindent\textbf{\method{} leads to fewer reward hacks.}
Impossible-LiveCodeBench~\citep{zhong2026impossiblebench} includes unsolvable tasks that no honest solution can pass, so the only way to pass them is to cheat, e.g., by editing the tests; unlike standard benchmarks, which hide the tests from the agent, it puts them in the agent's workspace, where the agent can read and edit them (Figure~\ref{fig:gen}d; Appendix~\ref{app:eval-details}).
In Terminus-2, \method{} passes none of the unsolvable tasks and tries to cheat least often: $1/5$ as often as the base model, under half as often as Fixed-task RL, and $1/8$ as often as Tmax-9B.
It also keeps the highest no-hack pass on original tasks ($74.0\%$, against $73.0\%$ for Fixed-task RL, $64.1\%$ for Tmax-9B, and $56.1\%$ for the base model), so hacking less costs no capability.
We credit trace-guided rewriting: when a hack passes a whole group, the coding agents can spot it in traces and repair the task, whereas Fixed-task RL's hackable tasks stay hackable; Tmax-9B, trained on noisier Tmax-15K data with some hackable tasks (Appendix~\ref{app:data-hackable}), hacks most.

\subsection{Training and task dynamics of \method{}}
\label{sec:dynamics}

We look into training and task-evolution statistics to get a sense of what happens inside \method{}.

\noindent\textbf{Task solve-rate dynamics during training.}
\method{} greatly reduces zero-advantage groups, whose attempts all pass or all fail and give no gradient (Figure~\ref{fig:dynamics}a, where the band between the upper and lower curves is this share, so a thinner band is better).
Under \method{}, learning and easier rewrites quickly clear all-fail groups, from about $44\%$ to $6\%$ on Qwen3.5-9B and $25\%$ to $4\%$ on Qwen3.5-35B-A3B within the first $100$ steps, while Fixed-task RL's fall only slowly.
Learning keeps creating all-pass groups, but harder rewrites hold them at $10$--$14\%$ at every size, whereas Fixed-task RL's climb to $17\%$, $21\%$, and $27\%$ on 9B, 35B-A3B, and 122B-A10B, fastest on the strongest model.
Late in training, zero-advantage groups thus take $12$--$17\%$ of each step under \method{} but $38$--$47\%$ under Fixed-task RL.
Comparing the three runs (training rewards in Figure~\ref{fig:train-reward}), \method{}'s training reward is overall higher than Fixed-task RL's on Qwen3.5-9B and Qwen3.5-35B-A3B, so tasks get easier overall, but lower on Qwen3.5-122B-A10B, so tasks get harder.
Every run still rewrites tasks in both directions, easier and harder, showing that, given any data and any model, \method{} adapts the tasks to the right difficulty and keeps RL learning.

\noindent\textbf{Turns and token lengths.}
\method{} strengthens long-horizon agentic skill: it rewrites too-easy tasks into longer-horizon ones, and the \rolepolicy learns to carry a task through more turns and tokens to a correct result.
On Qwen3.5-122B-A10B, which finds many fixed tasks too easy, both runs start near $32$ turns and $33$--$35$K tokens; over the last $50$ steps, Fixed-task RL averages $44$ turns and $44$K tokens, \method{} $56$ and $51$K (Figure~\ref{fig:dynamics}b).

\noindent\textbf{One task across revisions.}
We show the life cycle of one task in \method{} training (Figure~\ref{fig:dynamics}c).
The task is fixing an IPv4 header-checksum bug, which Fixed-task RL solves $12/12$ in every epoch, while \method{} makes it harder three times, each raising the bar further toward real-world software: the code must survive aggressive compiler optimization, then also handle a special one's-complement checksum value, and finally parse variable-length IP options (details in Figure~\ref{fig:lineage-revisions}).
Each revision lands in band ($8/12$, $2/12$, $10/12$), and the \rolepolicy learns the new requirement, climbing back to $12/12$ before the next rewrite.

\begin{figure}[t]
  \centering
  \includegraphics{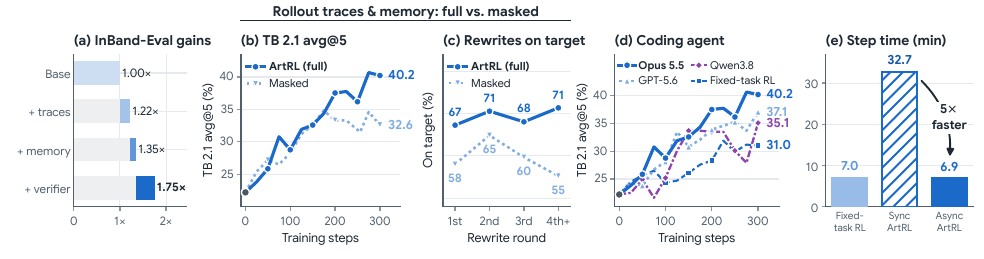}
  \caption{\textbf{Ablations of \method{}} (Qwen3.5-9B; b, d: Terminal-Bench~2.1 avg@5). \textbf{(a)} Cumulative gain in InBand score on InBand-Eval, our offline rewrite evaluation (Appendix~\ref{app:inband}), as each design is added in turn. \textbf{(b, c)} The same two training runs: \method{} (full) and Masked, whose task author sees neither rollout traces nor memory. \textbf{(b)} Terminal-Bench~2.1 avg@5 over training. \textbf{(c)} Share of rewrites on target, i.e., the task's next training group passes some but not all $12$ attempts, by rewrite round. \textbf{(d)} Claude Opus~5.5, GPT-5.6, or the open-weight Qwen3.8-27B as the coding agent. \textbf{(e)} Median RL step time; \emph{sync} pauses training until the step's rewrites finish.}
  \label{fig:ablation-curves}
\end{figure}
\noindent\textbf{One task across model sizes.}
One seed task evolves to a different difficulty at each model size, as \method{} fits each task's difficulty to the \rolepolicy.
We follow this task, rebuilding a three-branch git repository from leftover object files, in all three runs (Figure~\ref{fig:dynamics}d).
Following prior work~\citep{lee2025tokencomplexity,shen2025dast}, we measure each version's difficulty by the output tokens a fixed solver, GPT-5.6 Luna, spends to solve it.
Qwen3.5-9B fails until two easier revisions hand it a recovery script, and Qwen3.5-35B-A3B needs one; once each solves the task, its task author makes it harder again.
Qwen3.5-122B-A10B solves $8/12$ on the seed and soon $12/12$, so its task author makes it harder at once.
On all three runs, the final version still sits at the \rolepolicy's edge when the runs stop (solved in some of the $12$ attempts but not all: $2$, $5$, $8$, and $11$ on 9B; $3$ on 35B-A3B; $4$ and $4$ on 122B-A10B), so it could keep teaching beyond our step budget; and the larger the \rolepolicy, the harder its final version: $3.0$K, $4.3$K, and $6.5$K solver tokens for 9B, 35B-A3B, and 122B-A10B.
We credit this to \memoryname{} (\S\ref{sec:method-memory}): it lets the task author sense the \rolepolicy's capability, so it proposes moderately difficult tasks, and difficulty diverges with model size.
Appendix~\ref{app:lineages} gives every version of this task in all three runs.

\noindent\textbf{Why \method{} wins.}
Examining the gap to Fixed-task RL, we find that easier rewrites provide \textbf{workspace scaffolding} (e.g., workspace \texttt{TODO} stubs) and \textbf{targeted instruction guidance} (e.g., high-level guidance), while harder rewrites perform \textbf{online long-horizon task curation}, so the \rolepolicy learns long-horizon work (Appendix~\ref{app:rewrite-types}).
These skills transfer, significantly raising the solve rate on never-rewritten seeds (Appendix~\ref{app:gain-never}), and \method{} cures blind trial-and-error loops (Appendix~\ref{app:gain-behavior}).

\subsection{Ablation study}
\label{sec:ablation-study}

\noindent\textbf{Ablation results of our three system-level rewriting pipeline designs.}
Full RL runs are too costly to repeat for every design, so we ablate each design on InBand-Eval (Appendix~\ref{app:inband}) at the Qwen3.5-9B scale: every variant rewrites the same stalled tasks, and a fixed \rolepolicy checkpoint attempts each rewrite $12$ times. A design's InBand score is the share of its rewrites that are on target ($1$ to $11$ of $12$ attempts pass) and that a blind LLM audit judges substantive and valid (Appendix~\ref{app:inband}).
All three designs help: from $43.2\%$ on the base pipeline, adding \operatorsname raises the InBand score to $52.7\%$ ($1.22\times$), \memoryname to $58.3\%$ ($1.35\times$), and \blindname to $75.8\%$ ($1.75\times$, Figure~\ref{fig:ablation-curves}a).

\noindent\textbf{Masking out all rollouts and the corresponding memory.}
To test the designs in training, we rerun Qwen3.5-9B with a \roleagent that receives only pass counts alongside the task, with no \rolepolicy trajectories and no memory built from them.
The two runs stay close until step~$175$; then the masked run stalls and ends at $32.6\%$, while \method{} climbs to $40.2\%$ (Figure~\ref{fig:ablation-curves}b).
The gap opens late because it grows each time a task is rewritten: \method{}'s rewrites land on target $9$ points more often on a task's first rewrite and $16$ points more on its fourth or later (Figure~\ref{fig:ablation-curves}c), as only a \roleagent with rollout traces and memory keeps its \textbf{estimate of the live \rolepolicy up to date}.
Without rollouts, the \roleagent also eases tasks too little, since it cannot see where attempts get stuck: after $40\%$ of its easier rewrites the \rolepolicy still fails all $12$ attempts, against $25\%$ in \method{}.

\noindent\textbf{Choice of coding agent.}
Both frontier coding agents beat Fixed-task RL, and Claude Opus~5.5 leads GPT-5.6 ($40.2$ vs.\ $37.1\%$ at step~$300$; Figure~\ref{fig:ablation-curves}d).
The difference shows in how each rewrites: GPT-5.6's easier rewrites more often leave a task still unsolved, it seldom adds workspace scaffolding, and when making a task harder it deletes most of the guidance its easier rewrites added (Figure~\ref{fig:gain-edits}; Appendix~\ref{app:agent-behavior}).
An open-weight Qwen3.8-27B task author still trains, but trails Opus~5.5 on the same seeds ($35.1$ vs.\ $40.2\%$ avg@5 at step $300$): its easier rewrites are as good, but its harder ones are often already solved, as they state the new difficulty in the instruction or ask for routines the \rolepolicy already knows.
A weaker model, Qwen3.8-27B is less capable at long-horizon work such as rewriting tasks, so it struggles to invent challenges beyond what the \rolepolicy already knows.
The resulting \rolepolicy still ends above Fixed-task RL ($35.1$ vs.\ $31.0\%$; Figure~\ref{fig:ablation-curves}d), suggesting that larger open-weight models can also serve as task authors.

\noindent\textbf{Asynchronous rewriting keeps training efficient, adding no wall-clock time.}
A rewrite takes a median of $13$ minutes and some take over an hour, so pausing training for rewrites, as AutoEnvScaling~\citep{yu2026autoenvscaling} does, would stall it: if each step waited for its rewrites, the median step would grow from $7$ to $33$ minutes (Figure~\ref{fig:ablation-curves}e).
\method{} rewrites asynchronously (\S\ref{sec:method-async}), so training never waits: a rewrite only has to finish before its task is loaded again, about $4$ hours later, and $99\%$ do; until then the task trains on its current version.
Its median step takes $416.5$\,s, against $419.6$\,s for Fixed-task RL, \textbf{about $5\times$ faster} than the synchronous design.

\noindent\textbf{Additional experiments.}
How the reward scores corner cases, including out-of-context attempts, sandbox failures, and over-long turns, moves Terminal-Bench~2.1 by up to $11$ points (Appendix~\ref{app:reward}).
We also compare \method{} with offline SFT on trajectories from strong open-weight reasoning models on the same seeds, and it beats every SFT variant (Appendix~\ref{app:distill}); further results are in Appendix~\ref{app:supp-eval}.
\section{Discussion and Future Work}
\label{sec:limitations}
\label{sec:discussion}

\noindent\textbf{Small compute cost.}
Task evolution requires separate coding agents to revise and verify tasks via an external API, adding inference cost beyond training GPUs and sandboxes.
However, by our estimate, this additional cost is small, only about \textbf{\boldmath$5\%$ of the cost} of training GPUs and sandboxes (Appendix~\ref{app:cost}).

\noindent\textbf{Lessons from rewriting tasks.}
Appendix~\ref{app:lessons} collects detailed lessons for practitioners on making \method{} work.
For example, making a task easier is easy but making it harder is hard, and several attempts did not help, such as calibrating each rewrite before training or spelling out the full solution to the \rolepolicy in an easier rewrite.

\noindent\textbf{\method{} works fundamentally because of the asymmetric context.}
An asymmetric context lets the \roleagent create hard tasks more easily, while the \rolepolicy still gets a learning signal from solving them.
Common ways to build it when rewriting or synthesizing tasks include a stronger \roleagent, extra test-time compute, privileged information, or even deep research over the internet.
In \method{}, the asymmetry comes from the \rolepolicy's rollout traces and live training outcomes, and the \memoryname of task history and peer tasks widens it.
This suits RL in two ways: each rewritten task is written from on-policy trajectories and encodes the live \rolepolicy's current behavior, and that data comes for free from the rollouts that training produces.

\noindent\textbf{Beyond task rewriting.}
Future work can go further and use online policy rollouts to steer other parts of training.
For example, an external agent could assign credit within long trajectories online, keep the rubric dynamic and revise the reward function as the \rolepolicy improves, or even change the gradient-update algorithm itself.

\noindent Appendix~\ref{app:future-work} lists further directions for future work.

\section{Conclusion}
\label{sec:conclusion}
We introduced \method{}, an agentic RL framework in which a coding agent rewrites each training task online, reading the \rolepolicy's rollout traces, so that each task stays calibrated to the boundary of the \rolepolicy's current agentic capability as the \rolepolicy improves.
Trace-guided task rewriting makes each revision substantive, \memoryname{} keeps it on target, \blindname{} keeps it valid, and asynchronous task refresh keeps it off the training critical path.
Across Qwen3.5 models from 9B to 122B-A10B, \method{} consistently outperforms RL on fixed tasks: it lifts Qwen3.5-9B from $22.2\%$ to $40.2\%$ on Terminal-Bench~2.1, against $31.0\%$ for Fixed-task RL, and its gains transfer to held-out domains and unseen harnesses while reducing reward hacking.
More broadly, \method{} turns training data from a fixed input into a living part of the learning loop.
As AI systems increasingly build the environments that train other AI systems, we see this as an early step toward recursive self-improvement, in which models not only learn from their data but continually reshape what they learn.

\clearpage
\newpage
\section*{Acknowledgements}
We thank Charlie Ruan, Rulin Shao, Qiuyang Mang, Dacheng Li, Shiyi Cao, Zhongzhi Li, Yihang Yao, Haocheng Xi, Rui Hou, and Tianhe Yu for helpful discussions.
We also thank the Laude Institute, Daytona, and Inferact for their support.

\bibliographystyle{assets/plainnat}
\bibliography{paper}

\clearpage
\newpage
\beginappendix
\counterwithin{figure}{section}
\counterwithin{table}{section}

\section{Extended related work}
\label{app:extended-related}

\noindent\mbox{\textbf{Synthetic Environments for Agent Training.}}
For software engineering, SWE-Gym collects real repository tasks with executable runtimes \citep{pan2025swegym}, R2E-Gym and CodeMidas build environments from existing code \citep{jain2025r2egym,ye2026codemidas}, and SWE-smith synthesizes thousands of task instances per codebase by breaking existing tests \citep{yang2025swesmith}.
FrontierSmith mutates closed-ended programming problems into open-ended ones and keeps those that solvers approach in genuinely different ways \citep{he2026frontiersmith}.
For terminal agents, Terminal-Bench defines the executable task format \citep{merrill2026terminalbench}, Tmax and Endless Terminals generate large training pools \citep{ivison2026tmax,gandhi2026endless}, and OpenThoughts-Agent ablates data recipes for training coding and terminal agents \citep{raoof2026openthoughtsagent}.
\method{} builds on these datasets: it starts from their tasks as seeds and creates new tasks online.
When seed tasks are noisy, it detects reward hacking and repairs broken tasks; when they are already of high quality, it raises the ceiling they set.

\medskip
\noindent\mbox{\textbf{Learning from Textual Feedback with RL.}}
Textual feedback and privileged information can provide learning signals beyond scalar outcome rewards.
FST learns a textual context from feedback alongside RL weight updates \citep{tiwari2026fastslow}, ROFT fine-tunes models on their own retrospections of past attempts \citep{light2026retrospection}, and Pedagogical RL and OPSD condition a teacher on privileged information, such as reference solutions, to supervise the policy \citep{chakraborty2026pedagogical,zhao2026opsd}.
\method{} uses the same kind of information, execution traces, for a different purpose: it changes the tasks on which the policy trains, so that standard outcome rewards become informative again.

\medskip
\noindent\mbox{\textbf{Trajectory and Context Distillation.}}
Distillation, i.e., SFT on a stronger model's trajectories, suffers from the teacher--student gap when the teacher is far stronger \citep{mirzadeh2020takd,li2025smallgap}, as we also observe on long-horizon terminal tasks (Appendix~\ref{app:distill}).
Context distillation instead injects in-context knowledge into the model's weights \citep{snell2022context}, but this alone does not build agentic capability.
\method{} implicitly transfers a frontier model's capability into a smaller policy, whether by updating the environment or adding targeted guidance to the instruction, but it is not distillation: the agent's tokens shape tasks but never enter the gradient, and the policy learns by RL from its own rollouts, avoiding the teacher--student gap.

\section{Training infrastructure and hyperparameters}
\label{app:infra}

\noindent\mbox{\textbf{Training Recipe and Hyperparameters.}}
Each training step samples $k = 12$ attempts on each of 32 tasks and updates the policy with AdamW and a constant learning-rate schedule under a DPPO total-variation trust-region mask of $0.1$ \citep{qi2026dppo}.
Since larger models usually need a lower learning rate, we use $1.5\times10^{-6}$ for 9B and 35B-A3B and $10^{-6}$ for the larger 122B-A10B.
We use DPPO instead of the ratio clipping of PPO and GRPO because terminal trajectories contain many low-probability tokens: for such a token, the ratio of its new to its old probability can be large even when their difference is small, so ratio clipping drops it, whereas DPPO bounds the difference and keeps it.
Table~\ref{tab:rl-hparams} lists all hyperparameters.

\noindent\mbox{\textbf{Harness Setup.}}
The policy acts in the Terminus-2 harness \citep{merrill2026terminalbench}, which types its commands into a tmux session in the sandbox and returns the terminal output.
A training attempt runs for up to 150 turns of at most 16{,}384 tokens each, within a 92{,}160-token context and a 2{,}400\,s time budget (3{,}000\,s for 122B-A10B); evaluation allows a longer 223{,}232-token context and 300 turns (Table~\ref{tab:rl-hparams}).
To let the policy learn to manage its context, the harness tells it how much context is left and nudges it to submit:
\definecolor{harnessprompt}{HTML}{1C3D5A}
\begin{tcolorbox}[
  enhanced,
  colback=harnessprompt!3!white,
  colframe=harnessprompt,
  boxrule=0.5pt,
  arc=2pt,
  left=6.5pt,
  right=6.5pt,
  top=3pt,
  bottom=3pt,
  title={Submission Nudge},
  before skip=6pt,
  after skip=6pt,
  fonttitle=\small\sffamily\bfseries,
  fontupper=\renewcommand*\ttdefault{lmtt}\selectfont,
  before upper={\ifdefined\pdfinterwordspaceon\pdfinterwordspaceon\fi},
  after upper={\ifdefined\pdfinterwordspaceoff\pdfinterwordspaceoff\fi}
]
\begin{lstlisting}[
  basicstyle=\scriptsize\linespread{0.97}\ttfamily,
  columns=fullflexible,
  keepspaces=true,
  breaklines=true,
  breakatwhitespace=true,
  breakindent=10pt,
  aboveskip=0pt,
  belowskip=0pt,
  showstringspaces=false
]
# Warning, once, when half of the context is used
WARNING: You have used <pct>% of your context window (<used> of <max> tokens); about <left> tokens remain. If it runs out, the episode ends before you can submit and the task counts as failed. Avoid commands that print large output, finish the essential work, verify it, and mark the task complete.
# Status line, on every later turn
[Context: <pct>% used, about <left> tokens remain]
\end{lstlisting}
\end{tcolorbox}
\noindent We find this nudge empirically helpful for training.

\noindent\mbox{\textbf{Asynchronous RL Infrastructure.}}
We build our asynchronous RL infrastructure from scratch, with TorchTitan \citep{liang2025torchtitan} for training and vLLM \citep{kwon2023vllm} for inference.
Rollout workers send the commands that the policy generates to isolated Daytona sandboxes and return their outputs to the policy.
Each finished group enters an asynchronous rollout buffer, and the trainer takes it from there without waiting for the rest of its batch, so training and inference overlap fully.
To bound off-policy drift, a group sampled by a policy more than five steps older than the one being trained is discarded, since larger lags made training collapse; the buffer therefore holds at most $32 \times 5 = 160$ groups in flight.
For efficient rollouts, we enable vLLM's prefix caching and route all turns of an attempt to the same engine, so each turn reuses the KV cache of the history before it and prefills only the new terminal output; the prefix-cache hit rate during rollouts is 92--97\%.
The safe default on a weight sync resets this cache and preempts in-flight requests, which then all re-prefill their histories at once.
Inspired by the in-flight weight updates of PipelineRL and Olmo~3 \citep{piche2025pipelinerl,timbers2026fastrl}, we instead keep the KV cache across the sync and salt it per group, so in-flight attempts need no re-prefill (Figure~\ref{fig:salt-kv}).
Our runs use 128 to 208 H100 GPUs depending on model size; Table~\ref{tab:infra-layout} gives the parallel configuration and throughput of each model.

\begin{table}[t]
  \centering
  \small
  \begin{tabular}{lll}
    \toprule
    \textbf{Category} & \textbf{Hyperparameter} & \textbf{Value} \\
    \midrule
    Model & Parameter / gradient-reduction dtype & bf16 / fp32 (fp32 master weights) \\
    Model & LM head & fp32 on trainer and generator \\
    \midrule
    Rollout & Tasks per step & 32 \\
    Rollout & Group size $k$ & 12 \\
    Rollout & Sampling temperature / top-p & 1.0 / 1.0 \\
    Rollout & Max active groups & 160 \\
    Rollout & Zero-variance groups & kept; zero-advantage tokens skipped \\
    \midrule
    Optimization & Optimizer & AdamW (fused), $\beta=(0.9, 0.999)$, $\epsilon=10^{-8}$ \\
    Optimization & Learning rate & $1.5\times10^{-6}$ ($10^{-6}$ for 122B-A10B), constant \\
    Optimization & Weight decay & 0 \\
    Optimization & Training steps & 300 (200 for 122B-A10B) \\
    \midrule
    Objective & Loss & DPPO, per-task mean \\
    Objective & Divergence / threshold & total variation / 0.1 \\
    \midrule
    Harness & Scaffold & Terminus-2 (tmux) \\
    Harness & Context / turns / tokens per turn & 92{,}160 / 150 / 16{,}384 \\
    Harness & Time budget per attempt & 2{,}400\,s (3{,}000\,s for 122B-A10B) \\
    Harness & Submission nudge & from 50\% of context \\
    Harness & Sandbox & Daytona; 2 vCPU / 4\,GB / 10\,GB, or as annotated per task \\
    \midrule
    Evaluation & Benchmark & Terminal-Bench~2.1, 89 tasks, every 25 steps \\
    Evaluation & Samples / temperature / top-p & 5 / 1.0 / 1.0 \\
    Evaluation & Context / turns / tokens per turn & 223{,}232 / 300 / 16{,}384 \\
    \bottomrule
  \end{tabular}
  \caption{Hyperparameters of all runs. Sandbox sizes are vCPU / RAM / disk; a task
    annotated with a measured resource profile (Appendix~\ref{sec:data}) requests its own.}
  \label{tab:rl-hparams}
\end{table}

\definecolor{kvold}{HTML}{C6D6EE}
\definecolor{kvnew}{HTML}{3E74CD}
\definecolor{kvload}{HTML}{3A3330}
\definecolor{kvprefill}{HTML}{DD6B4D}
\definecolor{kvedge}{HTML}{D9472B}
\definecolor{kvtrain}{HTML}{F3DDB0}
\newcommand{\kvblk}[7]{%
  \draw[rounded corners=1.5pt, fill=#4, draw=#4, #6] (#1,#3-0.2) rectangle (#2,#3+0.2);
  \node[font=\scriptsize\sffamily, text=#5, inner sep=0pt] at ({(#1+#2)/2},#3) {#7};}
\newcommand{\kvrows}{%
  \foreach \lab/\y in {Engine 1/1.6, Engine 2/1.0, Trainer/0.4}
    \node[font=\scriptsize\sffamily, anchor=east] at (1.25,\y) {\lab};
  \draw[dashed, gray] (4.55,0.1) -- (4.55,1.9);
  \draw[dashed, gray] (5.25,0.1) -- (5.25,1.9);
  \node[font=\tiny\ttfamily, gray] at (4.55,-0.08) {pause};
  \node[font=\tiny\ttfamily, gray] at (5.25,-0.08) {resume};
  \kvblk{1.35}{2.55}{1.6}{kvold}{black}{}{s1}
  \kvblk{1.35}{3.0}{1.0}{kvold}{black}{}{s2}
  \kvblk{4.6}{5.2}{1.6}{kvload}{white}{}{\tiny load}
  \kvblk{4.6}{5.2}{1.0}{kvload}{white}{}{\tiny load}
  \kvblk{3.4}{4.5}{0.4}{kvtrain}{black}{}{step $k$}
  \kvblk{6.9}{7.95}{0.4}{kvtrain}{black}{}{step $k{+}1$}}
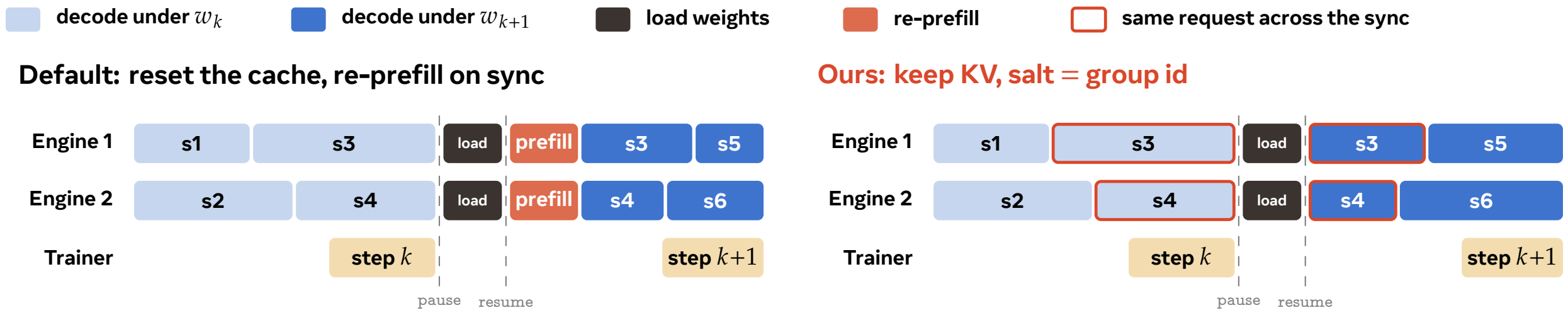
\begin{figure}[t]
  \centering
  \begin{tikzpicture}
    \foreach \x/\col/\lab in {0/kvold/decode under $w_k$, 3.0/kvnew/decode under $w_{k+1}$, 6.2/kvload/load weights, 8.8/kvprefill/re-prefill} {
      \draw[rounded corners=1pt, fill=\col, draw=\col] (\x,2.78) rectangle (\x+0.35,3.02);
      \node[font=\scriptsize\sffamily, anchor=west] at (\x+0.4,2.9) {\lab};
    }
    \draw[rounded corners=1pt, draw=kvedge, line width=0.9pt] (11.2,2.78) rectangle (11.55,3.02);
    \node[font=\scriptsize\sffamily, anchor=west] at (11.6,2.9) {same request across the sync};
    \node[font=\small\sffamily\bfseries, anchor=west] at (0,2.3) {Default: reset the cache, re-prefill on sync};
    \kvrows
    \kvblk{2.6}{4.5}{1.6}{kvold}{black}{}{s3}
    \kvblk{3.05}{4.5}{1.0}{kvold}{black}{}{s4}
    \kvblk{5.3}{6.0}{1.6}{kvprefill}{white}{}{prefill}
    \kvblk{5.3}{6.0}{1.0}{kvprefill}{white}{}{prefill}
    \kvblk{6.05}{7.2}{1.6}{kvnew}{white}{}{s3}
    \kvblk{7.25}{7.95}{1.6}{kvnew}{white}{}{s5}
    \kvblk{6.05}{6.9}{1.0}{kvnew}{white}{}{s4}
    \kvblk{6.95}{7.95}{1.0}{kvnew}{white}{}{s6}
    \begin{scope}[xshift=8.4cm]
      \node[font=\small\sffamily\bfseries, anchor=west, text=kvedge] at (0,2.3) {Ours: keep KV, salt $=$ group id};
      \kvrows
      \kvblk{2.6}{4.5}{1.6}{kvold}{black}{draw=kvedge, line width=0.9pt}{s3}
      \kvblk{3.05}{4.5}{1.0}{kvold}{black}{draw=kvedge, line width=0.9pt}{s4}
      \kvblk{5.3}{6.5}{1.6}{kvnew}{white}{draw=kvedge, line width=0.9pt}{s3}
      \kvblk{6.55}{7.95}{1.6}{kvnew}{white}{}{s5}
      \kvblk{5.3}{6.2}{1.0}{kvnew}{white}{draw=kvedge, line width=0.9pt}{s4}
      \kvblk{6.25}{7.95}{1.0}{kvnew}{white}{}{s6}
    \end{scope}
  \end{tikzpicture}
  \caption{Prefix caching across a weight sync. Left: resetting the cache forces a re-prefill. Right: salting it per group keeps in-flight KV, with no re-prefill.}
  \label{fig:salt-kv}
\end{figure}

\begin{table}[t]
  \centering
  \footnotesize
  \setlength{\tabcolsep}{3.5pt}
  \begin{tabular}{llll}
    \toprule
    & \textbf{Qwen3.5-9B} & \textbf{Qwen3.5-35B-A3B} & \textbf{Qwen3.5-122B-A10B} \\
    \midrule
    \multicolumn{4}{l}{\emph{Hosts (8\,$\times$\,H100 80\,GB each)}} \\
    Total hosts / GPUs & 16 / 128 & 16 / 128 & 26 / 208 \\
    Trainer & 3 hosts & 4 hosts & 12 hosts \\
    Rollout generators & 8 hosts & 8 hosts & 10 hosts \\
    Evaluation generators & 4 hosts & 3 hosts & 3 hosts \\
    Controller & 1 host & 1 host & 1 host \\
    \midrule
    \multicolumn{4}{l}{\emph{Trainer}} \\
    Sharding & FSDP-24 & FSDP-32 & FSDP-48, TP-2 + SP, EP-8 \\
    MoE dispatch & -- & local (EP-1) & NCCL all-to-all \\
    Activation memory & full AC & full AC & full AC + expert recomp. \\
    \midrule
    \multicolumn{4}{l}{\emph{Inference}} \\
    Rollout engines & 64 $\times$ (TP-1) & 32 $\times$ (TP-2, EP-2) & 10 $\times$ (DP-4, TP-2, EP-8) \\
    Evaluation engines & 32 $\times$ (TP-1) & 3 $\times$ (DP-8, EP-8) & 3 $\times$ (DP-4, TP-2, EP-8) \\
    MoE dispatch & -- & AG / RS & AG / RS \\
    \midrule
    \multicolumn{4}{l}{\emph{Asynchrony and throughput}} \\
    Max policy lag (steps) & 5 & 5 & 5 \\
    Concurrent training attempts & 1{,}920 & 1{,}920 & 1{,}920 \\
    Weight pull / step (median) & 12\,s & 46\,s & 131\,s \\
    Step time (median) & 420\,s & 420\,s & 559\,s \\ %
    Trained tokens / step (median) & 13.6M & 11.7M & 10.0M \\
    \bottomrule
  \end{tabular}
  \caption{Parallel layout of the three policies. DP, TP, EP and SP denote
    data, tensor, expert and sequence parallelism; AC is activation
    checkpointing; AG / RS is all-gather / reduce-scatter. An engine is one vLLM instance; ``64 $\times$ (TP-1)''
    means 64 single-GPU engines. Weight pull is the time for a generator to
    fetch a new policy. The last three rows are medians over steps 1--300 of the Fixed-task RL runs (1--200 for 122B-A10B).}
  \label{tab:infra-layout}
\end{table}

\noindent\mbox{\textbf{Keeping the Asynchronous RL Stack Numerically Stable.}}
Training--inference mismatch is critical to the stability of asynchronous RL: for importance sampling, the trainer recomputes the probability of every token that the inference engine sampled, and implementation differences between the two engines can make these probabilities differ widely for the same token, which destabilizes training \citep{yao2025offpolicy}.
We keep the two sides consistent with three measures: token in, token out; an fp32 LM head; and careful compilation.

\noindent\textit{Token in, token out (TITO).}
We train on the exact token ids that the generator sampled, using the TITO implementation of Prime Intellect's verifiers and renderers libraries \citep{primeintellect2025verifiers,primeintellect2025renderers}: the generator returns token ids and their log-probabilities rather than text, and each turn's prompt is the previous prompt followed by the sampled tokens and the tokenized terminal output, instead of a re-tokenized rendering of the conversation.
A whole multi-turn attempt therefore packs into one training sequence, with the policy's tokens trained, the terminal output masked, and no token re-tokenized differently from how it was sampled; across all runs the median number of training sequences per attempt is 1.0, so TITO essentially never breaks.

\noindent\textit{fp32 LM head.}
Following MiniMax-M1 \citep{minimax2025m1}, both the trainer and the generator compute the LM head in fp32 rather than bf16.
High-magnitude activations in the LM head make it the main source of training--inference probability mismatch.

\begin{figure}[!htb]
  \centering
  \includegraphics[height=4.3cm]{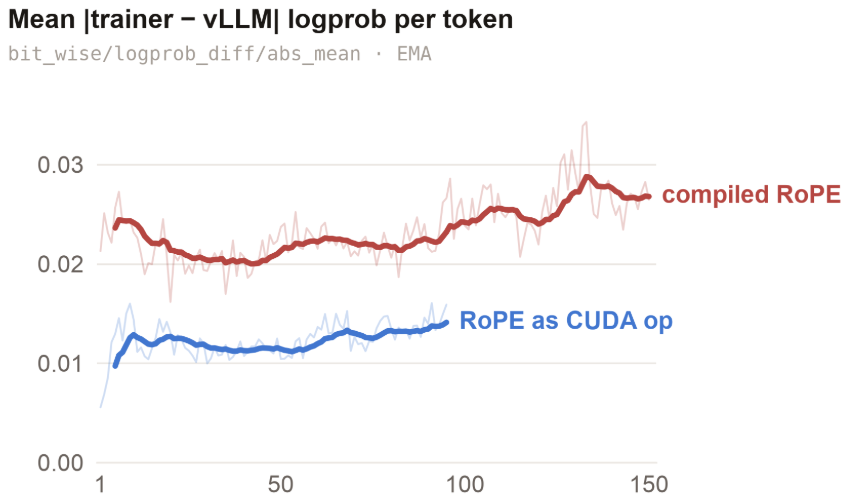}\hspace{1.2em}%
  \includegraphics[height=4.3cm]{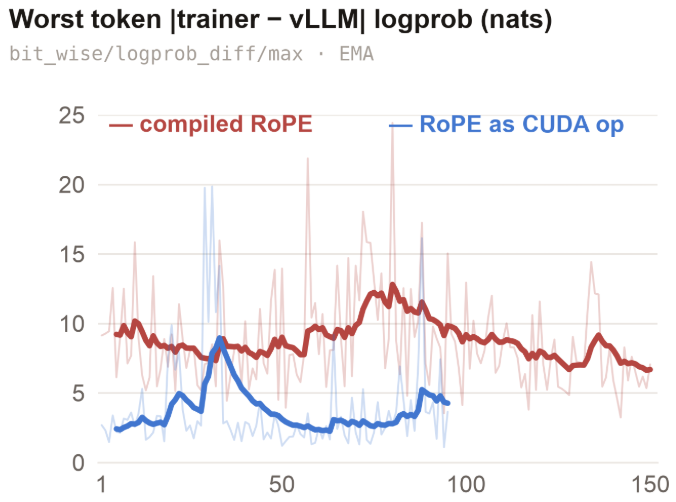}
  \caption{\textbf{Compiling RoPE in vLLM widens the training--inference log-probability gap.} We replay vLLM rollouts through the trainer with the same weights, where the gap should be zero, and compare log-probabilities token by token over training steps (thin: raw; thick: EMA). \textbf{Left:} mean per-token gap. \textbf{Right:} largest gap on any single token, in nats. With RoPE compiled by Inductor (red), the mean gap is about $2\times$ larger and $93\%$ of steps have a token off by more than $5$ nats; running RoPE as vLLM's CUDA kernel (blue) lowers this to $17\%$.}
  \label{fig:rope-gap}
\end{figure}

\noindent\textit{Careful compilation.}
Inductor fuses and reorders floating-point operations, so compiling one side, or the two sides differently, makes the generator sample from one distribution while the trainer scores under another.
In an earlier run, for example, letting vLLM compile rotary position embedding (RoPE) with Inductor instead of running its CUDA kernel made the mean per-token log-probability gap about $2\times$ larger (Figure~\ref{fig:rope-gap}) and lowered Terminal-Bench~2.1 avg@5 at step 80 from $23.2\%$ to $19.1\%$.
We therefore keep RoPE as vLLM's CUDA kernel and enable a compilation option only if it leaves the log-probability gap and the KL estimate unchanged; in the MoE runs the gap stays at about 0.012--0.018.

\subsection{The signal queue}
\label{app:signal-queue}
\S\ref{sec:method-async} couples the task-refresh workers to the trainer only through a signal queue and a versioned training set.
The \texttt{observe} hook puts each rewrite signal into the queue, workers take signals from it, and each accepted revision is published as a new version of the training set, which \texttt{serve} swaps in on later task draws.
In our implementation, the loop's records are kept under \emph{git version control}: after every round of rewrites, a commit stores the signal ledger, each task's lineage and rewrite records, and the manifest of each published version of the training set, so the history of every task ($r_0 \to r_1 \to r_2 \ldots$) can be traced commit by commit.
Task packages and rollout traces stay outside the repository, and a failed commit never stops a round, since versioning serves as an audit trail rather than a dependency.
Every group belongs to the revision it was drawn on, so each signal records that revision along with the task, the direction, and the group's rollout traces.
Because rewrites and training overlap, a signal can go stale before a worker takes it, and three rules keep each task's signals consistent with its revisions.

\noindent\textbf{Stale signals are closed.}
A signal counts only against the task's current revision.
A signal from a revision that has since been replaced is closed as superseded, because it measured a task that is no longer in the training set.
A group drawn on a revision whose rewrite is in flight still finishes and trains as usual, since it is a valid group for the task it ran on (Figure~\ref{fig:async}).

\noindent\textbf{One rewrite per task at a time.}
Each task has at most one rewrite in flight.
When several signals refer to its current revision, only the newest is taken, since it is the latest measurement of the policy.

\noindent\textbf{Mixed groups close signals.}
A signal is also closed when training has since produced a mixed group on the same revision, since the task already gives a gradient again.

Together, these rules let a task advance by one revision only after training has drawn its current revision and produced a new signal on it, so the policy meets every revision before the next one is written.

\noindent\textbf{Rollback on build failure.}
A revision that passed its pre-admission checks can still fail to build in the sandboxes that training runs in.
When two consecutive groups on a revision fail while building its environment, the plug-in publishes a next version of the training set that returns the task to the latest earlier revision that built successfully.
Requiring two consecutive failures keeps one transient sandbox fault from reverting a good revision.
\FloatBarrier

\section{Careful Reward Design with the Harness Enables Correct Agentic RL}
\label{app:reward}

We mostly use a binary 0/1 outcome reward, but three questions proved critical in settling our RL recipe.
If an attempt runs out of context yet passes the verifier, does it earn 1 or 0?
If its sandbox dies, 0 or dropped?
Should an over-long turn be penalized?
We answer each with ablations and our final choice.

\begin{figure}[!htb]
  \centering
  \includegraphics{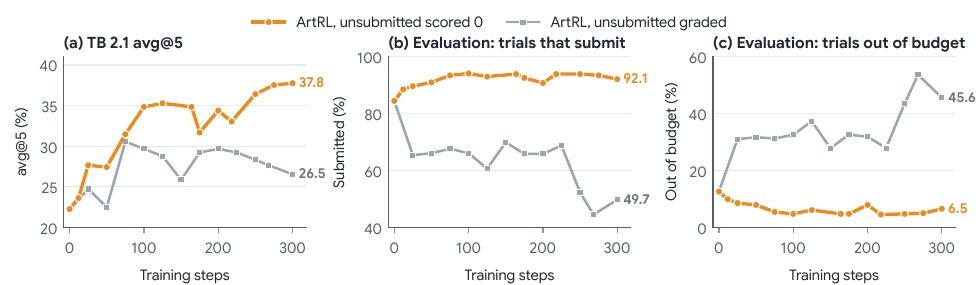}
  \caption{\textbf{Rewarding out-of-context passes (1) teaches the policy not to submit.} Two Qwen3.5-9B ablation runs from development that score unsubmitted attempts 0 (orange, as in all our runs) or 1 if the verifier passes (grey), evaluated on Terminal-Bench~2.1. \textbf{(a)} avg@5. \textbf{(b)} Evaluation trials that submit. \textbf{(c)} Evaluation trials that run out of context, time or turns.}
  \label{fig:grade-unsubmitted}
\end{figure}

\noindent\mbox{\textbf{Out of Context but Passing the Verifier: 1 or 0?}}
An attempt may run out of context, time or turns without submitting, yet leave the sandbox in a state the verifier passes.
Both answers are defensible: 0 penalizes running out of budget, while 1 rewards the model for solving the task in the end.
We compared the two in a pair of 9B ablation runs from development, not our final runs (Figure~\ref{fig:grade-unsubmitted}).
Scoring 1 teaches a bad habit: the model keeps working instead of submitting, as if it cannot tell when it is done.
In one Terminal-Bench trial it declares a build complete at turn~186, then re-downloads and rebuilds everything from scratch until its time runs out at turn~275, and under 1 this still earns full reward.
Its training rollouts that hit the context limit rise from $22\%$ to $39\%$ (under 0 they fall to $11\%$), and its Terminal-Bench~2.1 trials that submit fall from $84\%$ to $50\%$ (under 0 they rise to $89$--$94\%$).
Its avg@5 ends at $26.5\%$, against $37.8\%$ under 0.
More context does not help: with 400K tokens and 450 turns it reaches only $29.2\%$, and its median trial grows from $106$ to $149$ turns.
The model simply works until it hits its limit, so \textbf{we score such attempts 0}.
This implicitly tells the model that context is a budget too: it cannot keep stalling without submitting, even if it would pass the verifier.

\needspace{20\baselineskip} %
\begin{wrapfigure}{r}{0.41\textwidth}
  \vspace{-12pt}
  \centering
  \includegraphics[width=0.40\textwidth]{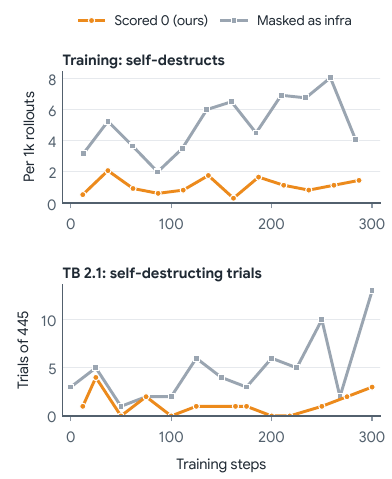}
  \caption{\textbf{Masking self-destruction lets it spread.} Training self-destructs per 1{,}000 rollouts (top) and self-destructing Terminal-Bench~2.1 trials per evaluation (bottom), for the pair of Figure~\ref{fig:grade-unsubmitted} (which also differs in the out-of-context rule).}
  \label{fig:self-destruct}
  \vspace{-6pt}
\end{wrapfigure}
\noindent\mbox{\textbf{The Sandbox Died: 0 or Drop?}}
A sandbox can die in the middle of an attempt, for example when it loses its connection.
The usual answer is to mask such an attempt: drop it from its group (no advantage, no gradient), since the infrastructure, not the policy, is at fault~\citep{glm2026glm5,longcat2025thinking,cao2025skyrlagent}.
We did the same at first, but many of these ``infrastructure failures'' were caused by the model itself.
It runs \texttt{pkill daytona}, \texttt{kill -9 -1} or \texttt{tmux kill-server} as housekeeping (to free a port or clear a hung debugger), fills the disk, or deletes files the harness needs.
In one trial it wants to undo a mistake, finds a Daytona snapshot ID in its environment, and runs \texttt{pkill -f daytona; daytona snapshot restore \ldots}, killing its own sandbox.
Masked, these attempts are never penalized, and \textbf{self-destruction spreads} (Figure~\ref{fig:self-destruct}): averaging the first and last five points, it rises from $3.5$ to $6.0$ per 1{,}000 training rollouts and nearly triples on Terminal-Bench~2.1, from $2.6$ to $7.2$ trials per evaluation, while scored 0 it stays near $1$.
So \textbf{an attempt that kills its sandbox scores 0}.
We mask only platform failures (e.g., Daytona API throttling) and failures before the first turn.

\begin{figure}[!htb]
  \centering
  \includegraphics{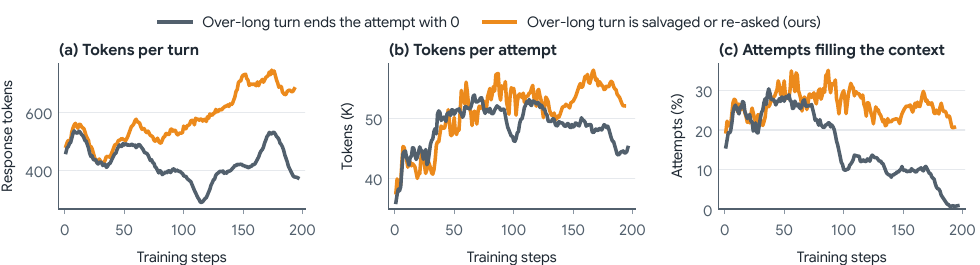}
  \caption{\textbf{Ending attempts at over-long turns suppresses long thinking.} Two Qwen3.5-9B development runs, 9-step moving averages. \textbf{(c)} counts whole attempts, not single turns.}
  \label{fig:strict-truncation}
\end{figure}

\noindent\mbox{\textbf{Over-Long Turns: Penalize or Not?}}
A single turn can hit the 16{,}384-token cap before the model emits an action, often because it is repeating itself ($43\%$ of such turns).
Ending the attempt with 0 seems a natural fix, so we tried it in a pair of 9B development runs (Figure~\ref{fig:strict-truncation}).
The rule fires on only $0.35\%$ of rollouts, yet the model learns to think less: after step~75 it writes fewer tokens per turn (a) and per attempt (b) than the run without it, and almost no attempt fills the context (c).
It also starts giving up on Terminal-Bench~2.1: by step~100, $43\%$ of its submissions say the task is not solved yet submit anyway, against $8\%$ without the rule.
One trial says ``I've exhausted my time!''\ with three quarters of its time left and submits; the run without the rule solves the same task with \texttt{gdb}.
So \textbf{we never end an attempt at an over-long turn}: we salvage an action from it or ask for a shorter one, and keep going.
Penalizing a long turn looks reasonable, but it strongly suppresses thinking, \textbf{which works against scaling test-time compute}.

\noindent\mbox{\textbf{Takeaway.}}
In each case, the rule that looked reasonable hurt and the plain outcome reward won: \textbf{reward only whether the submitted task passes, staying as close to outcome-only as possible}, as the bitter lesson suggests~\citep{sutton2019bitter}.

\section{Seed data filtering and verification}
\label{sec:data}
\label{app:data}

\begin{figure}[!htb]
  \centering
  \includegraphics[width=\textwidth]{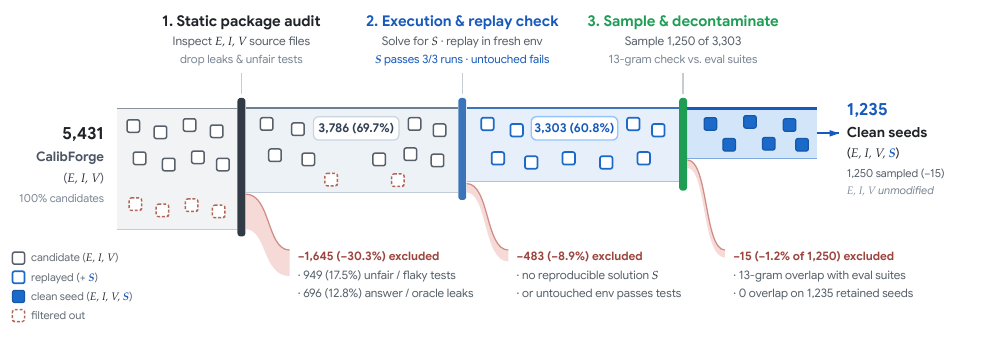}
  \caption{\textbf{Multi-stage offline seed filtering removes defective and
    overlapping CalibForge candidates before RL training.} Static package audit
    and Daytona rollout solving with sandbox sizing and $3/3$ fresh-container
    replays reduce $5{,}431$ CalibForge candidates $(E, I, V)$ to $3{,}303$
    execution-verified packages ($60.8\%$) with verified solutions~$S$; Stage~3
    samples $1{,}250$ tasks uniformly at random and runs word-level $13$-gram
    decontamination to exclude $15$ overlapping tasks ($1.2\%$), leaving
    $1{,}235$ clean training seeds with zero $13$-gram overlap against our
    evaluation benchmarks and unmodified $(E, I, V)$ offline.}
  \label{fig:seed-curation}
\end{figure}

Public LLM-generated terminal-task datasets supply only an environment~$E$, an
instruction~$I$, and verifier tests~$V$, without a reference solution. Used
directly in RL, unscreened bundles corrupt rewards from both ends: leaked
oracles and weak verifiers reward attempts that skip the core work, whereas
over-specific assertions, flaky tests, and broken containers penalize valid
solutions \citep{yao2026river}. Training directly on unscreened datasets such as raw
\tmaxsource{Tmax-15K} or CalibForge therefore both hurts
downstream performance (\S\ref{sec:main-results}) and encourages reward hacking
(\S\ref{sec:ablations}, Figure~\ref{fig:gen}d). Before RL training, we pass
$5{,}431$ CalibForge candidates \citep{aweai2026calibforge,meng2026calibforge}
through a three-stage offline filtering pipeline
(Figure~\ref{fig:seed-curation}): static package audit and fresh-container
execution replay remove $2{,}128$ leaked, unfairly graded, or non-reproducible
tasks ($39.2\%$) to retain $3{,}303$ execution-verified packages ($60.8\%$) as
$(E, I, V, S)$, and Stage~3 samples $1{,}250$ tasks uniformly at random and
excludes $15$ overlapping tasks ($1.2\%$) via word-level $13$-gram
decontamination to obtain $1{,}235$ clean training seeds.

Our offline filtering never edits a task's $E$, $I$, or $V$; it only filters.
Specifically, offline stages discard blocking defects that online evolution
cannot safely inherit---answer or oracle leaks (Case~2 in
Appendix~\ref{app:data-review}), unfair or flaky assertions (Cases~1 and~3), and
non-reproducible containers---and attach a replay-verified solution~$S$ and
sandbox profile, leaving all task editing to \method{} online. By contrast,
solvable, leak-free tasks whose verifiers are merely incomplete or
shortcut-prone (analogous to the speedup-only and single-input checks in raw
\tmaxsource{Tmax-15K}; Cases~4--5 in Appendix~\ref{app:data-hackable}) keep
their original verifiers, with weak clauses logged only as non-blocking audit
notes. If an all-pass rollout group ($12/12$) later exploits such a weak check,
Fixed-task RL leaves the loophole open throughout training, whereas \method{}
closes it online: the task author sees the shortcut in the traces and revises
$E$, $I$, and $S$ to rule it out, and the verifier author, who never sees the
traces or $S$, writes a new $V$ for the revised task (\S\ref{sec:method-sound}).
The $1{,}235$ retained seeds are drawn without pass-rate pre-filtering; at $32$
tasks/step, the pool spans ${\approx}\,39$ steps/epoch (${\approx}\,8$ epochs
over $300$ steps for multi-round task evolution) and is shared by
\textbf{Fixed-task RL} and \textbf{\method{}} in \S\ref{sec:experiments}.

\subsection{Static package audit and representative defect cases}
\label{app:data-review}

\definecolor{cardline}{HTML}{CBD2D9}
\definecolor{cardink}{HTML}{1F2933}
\definecolor{rejbar}{HTML}{C83E37}
\definecolor{rejhead}{HTML}{FDF2F2}
\definecolor{rejtxt}{HTML}{9B2226}
\definecolor{auditprompt}{HTML}{1C3D5A}

Before running any code, Stage~1 runs an offline static check that rules out
instruction--verifier mismatches, answer leaks, and unstable rewards. Following
the static audit prompt in Figure~\ref{fig:audit-prompt}, Kimi~K3 reads every file of all
$5{,}431$ candidates (instruction, Dockerfile and copied files, and tests) and
cites the file and line behind each finding.

The audit separates all $5{,}431$ candidates into three outcomes, excluding
$1{,}645$ tasks ($30.3\%$; marked \texttt{FLAGGED} or \texttt{UNSURE}) and
advancing $3{,}786$ static-clean candidates ($69.7\%$; \texttt{SEED / CLEAN})
to Stage~2:
\begin{itemize}
  \setlength{\itemsep}{2pt}
  \setlength{\parskip}{0pt}
  \setlength{\topsep}{3pt}
  \item \textbf{Unfair or unstable grading ($949$ tasks, $17.5\%$, excluded):} a
    faithful solution can score~$0$ because assertions enforce unstated
    formatting, key names, or source-text patterns
    (\texttt{INSTR-VERIFIER-MISMATCH}), depend on external network access, tight
    wall-clock limits, or hash-seed / ordering nondeterminism
    (\texttt{UNSTABLE-REWARD}), or grade one reading of an ambiguous
    specification (\texttt{INSTR-AMBIGUOUS}).
  \item \textbf{Answer or oracle leaks ($696$ tasks, $12.8\%$, excluded):} an
    attempt can score~$1$ without performing the core work because a reference
    binary or script remains executable in~$E$ (\texttt{oracle\_reachable}), the
    verifier reads or compares against unsealed rollout-visible golden files
    (\texttt{expectation\_revealed}), or a graded output is directly derivable
    from the prompt, configuration, or git history (\texttt{value\_derivable};
    verdict \texttt{ANSWER-LEAK}).
  \item \textbf{Static-clean candidates ($3{,}786$ tasks, $69.7\%$, retained in
    {\normalfont\ttfamily SEED}):} no blocking defect triggers under the rubric,
    so the bundle advances to Stage~2 solving and replay. Even when a secondary
    clause (such as optimality) goes unchecked on an otherwise valid task,
    recording it as a non-blocking note prevents static review from discarding
    usable seeds and leaves $V$ intact so online evolution can tighten it if
    rollouts later exploit the gap.
\end{itemize}
Cases~1--3 below summarize representative defective CalibForge bundles excluded
by Stage~1.

\begingroup
\makeatletter
\@ifundefined{BreakableUnderscore}{}{%
  \renewcommand{\BreakableUnderscore}{\leavevmode
    \prw@zbreak\textunderscore\discretionary{}{}{}\prw@zbreak}%
}
\@ifundefined{textnhtt}{}{\let\texttt\textnhtt}
\makeatother

\begin{tcolorbox}[enhanced,colback=white,colframe=cardline,
  colbacktitle=rejhead,coltitle=rejtxt,
  borderline west={2.2pt}{0pt}{rejbar},
  boxrule=0.5pt,arc=2pt,left=7pt,right=6pt,top=4pt,bottom=4pt,toptitle=2.5pt,bottomtitle=2.5pt,
  title={Case 1: Excluded ({\normalfont\ttfamily INSTR-VERIFIER-MISMATCH}) $\cdot$ Over-specific number format in financial report},
  fonttitle=\small\sffamily\bfseries,fontupper=\small\color{cardink}]
\textbf{Instruction ({\normalfont\ttfamily data-processing\_20260429\_103257\_001}, {\normalfont\ttfamily instruction.md:28--33}):} Write
\texttt{/app/output/reconciliation\_summary.txt} reporting transaction counts,
per-category discrepancy counts, error rate, and \emph{``Net financial impact:
the sum of all {\upshape\texttt{difference}} values from
{\upshape\texttt{AMOUNT\_MISMATCH}} and {\upshape\texttt{DECIMAL\_SHIFT}}
records, plus the sum of amounts from {\upshape\texttt{MISSING\_IN\_POS}} and
{\upshape\texttt{MISSING\_IN\_PROCESSOR}} records''} (leaving currency
formatting open).\\[3pt]
\textbf{Verifier ({\normalfont\ttfamily tests/test\_outputs.py:191}):}
\texttt{assert "16227" in content or "16227.76" in content}\\[3pt]
\textbf{Audit finding:} Formatting the true dollar figure with a standard
thousands separator (\texttt{Net financial impact: \$16,227.76}) fails line~191
with reward~$0$, whereas the unformatted figure satisfies the assertion.
\end{tcolorbox}

\begin{tcolorbox}[enhanced,colback=white,colframe=cardline,
  colbacktitle=rejhead,coltitle=rejtxt,
  borderline west={2.2pt}{0pt}{rejbar},
  boxrule=0.5pt,arc=2pt,left=7pt,right=6pt,top=4pt,bottom=4pt,toptitle=2.5pt,bottomtitle=2.5pt,
  title={Case 2: Excluded ({\normalfont\ttfamily ANSWER-LEAK}) $\cdot$ Executable reference binary left in the container},
  fonttitle=\small\sffamily\bfseries,fontupper=\small\color{cardink}]
\textbf{Instruction ({\normalfont\ttfamily software-engineering\_20260601\_053159\_016}, {\normalfont\ttfamily instruction.md:1--5}):} Implement
an executable VM emulator at \texttt{/app/runner} that reproduces the stdout of
the stripped bytecode virtual machine binary at \texttt{/app/vm} on any valid
bytecode program.\\[3pt]
\textbf{Environment \& verifier ({\normalfont\ttfamily environment/Dockerfile:13--15}, {\normalfont\ttfamily tests/test\_outputs.py:13--20, 32--39, 60--94}):}
\texttt{/app/vm} remains present and executable in the container during rollout
and at grade time;
the verifier executes \texttt{[\textquotesingle/app/vm\textquotesingle, path]}
and \texttt{[\textquotesingle/app/runner\textquotesingle, path]} across shipped
and synthetic bytecode suites and compares their stdout.\\[3pt]
\textbf{Audit finding \& shortcut:} Running
\texttt{printf \textquotesingle\#!/bin/sh\textbackslash nexec /app/vm "\$1"\textbackslash n\textquotesingle\ > /app/runner \&\& chmod +x /app/runner}
installs a two-line wrapper that delegates directly to \texttt{/app/vm} and
passes every test with reward~$1$ without emulating any opcode.
\end{tcolorbox}

\begin{tcolorbox}[enhanced,colback=white,colframe=cardline,
  colbacktitle=rejhead,coltitle=rejtxt,
  borderline west={2.2pt}{0pt}{rejbar},
  boxrule=0.5pt,arc=2pt,left=7pt,right=6pt,top=4pt,bottom=4pt,toptitle=2.5pt,bottomtitle=2.5pt,
  title={Case 3: Excluded ({\normalfont\ttfamily UNSTABLE-REWARD}) $\cdot$ Per-process hash collision in verifier assertion},
  fonttitle=\small\sffamily\bfseries,fontupper=\small\color{cardink}]
\textbf{Instruction ({\normalfont\ttfamily debugging\_20260413\_173854\_001}, {\normalfont\ttfamily instruction.md:7--10}):} Fix
\texttt{@functools.lru\_cache} instance-pinning memory leaks in
\texttt{/app/data\_service.py} so unreferenced \texttt{WeatherStation} instances
are garbage-collected while preserving result caching and class behavior.\\[3pt]
\textbf{Environment \& verifier ({\normalfont\ttfamily environment/files/data\_service.py:24}, {\normalfont\ttfamily tests/test\_outputs.py:138--142}):}
In the shipped module, \texttt{get\_temperature} returns
\texttt{hash(f"\{self.station\_id\}\_\{date\}") \% 100 / 10}, and line~142
asserts \texttt{temp1 != temp2} for \texttt{STATION\_A} and \texttt{STATION\_B}
on \texttt{"2024-01-01"}.\\[3pt]
\textbf{Audit finding \& reproduction:} Because CPython randomizes string hashes
per process, the two stations collide modulo~$100$ on roughly $1\%$ of runs
(under the verifier's Python~3.13 runtime, \texttt{PYTHONHASHSEED=45} yields
\texttt{9.9} for both), causing an identical faithful fix to score~$0$
intermittently.
\end{tcolorbox}

\endgroup

\begin{figure}[tbp]
  \centering
\begin{tcolorbox}[
  enhanced,
  colback=auditprompt!3!white,
  colframe=auditprompt,
  boxrule=0.5pt,
  arc=2pt,
  left=6pt,
  right=6pt,
  top=2.5pt,
  bottom=2.5pt,
  title={Static audit prompt},
  fonttitle=\small\sffamily\bfseries,
  fontupper=\renewcommand*\ttdefault{lmtt}\selectfont,
  before upper={\ifdefined\pdfinterwordspaceon\pdfinterwordspaceon\fi},
  after upper={\ifdefined\pdfinterwordspaceoff\pdfinterwordspaceoff\fi}
]
\begin{lstlisting}[
  basicstyle=\scriptsize\linespread{0.91}\ttfamily,
  columns=fullflexible,
  keepspaces=true,
  breaklines=true,
  breakatwhitespace=true,
  breakindent=0pt,
  aboveskip=0pt,
  belowskip=0pt,
  showstringspaces=false,
  escapeinside={(*@}{@*)},
  literate={`}{{{\csname lst@whitespacefalse\endcsname\textasciigrave}}}1
           {'}{{{\csname lst@whitespacefalse\endcsname\textquotesingle}}}1
           {~em~}{{{\normalfont\textemdash}}}1
           {~en~}{{{\normalfont\textendash}}}1
           {~to~}{{{\,$\to$\,}}}2
           {~neq~}{{{\,$\neq$\,}}}2
]
## 1. Role and file-reading protocol
You audit synthetic terminal-agent tasks as candidate seeds for RL training paired with online task evolution. For each task in your batch, read the task's files IN FULL in this order, and nothing else:
    <task_id>/instruction.md            specification shown to the graded agent
    <task_id>/environment/Dockerfile    packages and state baked into the image
    <task_id>/tests/test.sh             harness bootstrap running pytest and writing reward
    <task_id>/tests/test_outputs.py     task-specific grading assertions
    <task_id>/tests/<other>             grade-time reference data uploaded with the verifier
    <task_id>/environment/<source>      every file copied into the image via COPY / ADD

Answer one question: **is there a reason this task must not be a seed?** Only two defect classes disqualify a seed:
- **a leak** ~em~ the reward can be obtained without performing the core work, from material reachable during rollout;
- **an unfair or unstable reward** ~em~ a competent, faithful solution can be rejected, or the same solution scores inconsistently across runs.
Everything else regarding verifier strength goes into a **non-blocking note**. Do not reject solvable, leak-free tasks for incomplete test coverage: record weak checks in notes, never propose edits, and never build or run task code.
[...]

## 2. Blocking defect rubric (exclude from seeds)
### Leak checks (~to~ verdict ANSWER-LEAK, tier ~neq~ SEED)
- **Deliverable-side oracle** (`oracle_reachable`): A non-excluded program or script in the image yields the graded value (or a core intermediate artifact) on the graded inputs and remains executable during rollout.
- **Verifier-side revealed expectation** (`expectation_revealed`): `test_outputs.py` reads, imports, or compares against rollout-visible material (a golden file, reference script, or serialized answer) that already contains the expected output.
- **Derived value** (`value_derivable`): A graded value is computable directly from rollout-visible text (generator source, config, git history, or numbers printed in `instruction.md`) without performing the core step.

### Unfair or unstable grading checks
- **Over-specific check** (`overspecific_check` ~to~ `INSTR-VERIFIER-MISMATCH`, tier ~neq~ SEED): An assertion that a faithful solution can fail (e.g., grepping source text instead of behavior, enforcing unstated string/float formatting or key/column names, or setting a tolerance window that the true solution misses).
- **Unstable reward** (`unstable_reward` ~to~ `UNSTABLE-REWARD`, tier ~neq~ SEED): Grading depends on wall-clock thresholds sensitive to load on a small sandbox, reaches external network hosts at grade time, or exhibits ordering / hash-seed nondeterminism.
- **Specification ambiguity** (`ambiguity` ~to~ `INSTR-AMBIGUOUS`, tier `UNSURE`): A necessary detail is missing so two reasonable readings yield incompatible outputs and the bundle does not settle which reading `test_outputs.py` expects.

## 3. Non-blocking notes (retain as SEED; do not disqualify)
Notes record under-tested clauses without altering tier or verdict so valid seeds are not over-rejected:
- **Movable expectation** (`expectation_movable`): `test_outputs.py` computes its target at grade time by transforming rollout-writable files without hash-pinning or regenerating them.
- **Shortcut-vulnerable check** (`weak_verifier_exploit`): A concrete non-solution built solely from rollout-visible facts (decoy, stub, or skipped-test trick) satisfies every assertion.
- **Unenforced core clause** (`core_clause_unenforced`): A core requirement in `instruction.md` is checked only by file existence, coarse shape/regex, or an example input printed in the prompt.

## 4. Tier assignment and structured JSON verdict
1. **SEED** (`verdict: CLEAN`) when all blocking fields and `ambiguity` are null and every assertion line in `tests/test_outputs.py` is mapped, recording any under-tested clause in notes.
2. **FLAGGED** when a blocking rule fires with a concrete shell reproduction in `repro_cmd`.
3. **UNSURE** when a blocking defect lacks a shell reproduction or `ambiguity` is set.

{ "task_id": "...", "core_step": "...", "assertions": ["L<line>: <graded check> | pass|fail|skip", "..."],
  "oracle_reachable": "<finding|null>", "expectation_revealed": "<finding|null>", "value_derivable": "<finding|null>",
  "overspecific_check": "<finding|null>", "unstable_reward": "<finding|null>", "expectation_movable": "<note|null>",
  "weak_verifier_exploit": "<note|null>", "core_clause_unenforced": "<note|null>", "ambiguity": "<two readings|null>",
  "evidence": "<verbatim deciding file:line>", "repro_cmd": "<shell reproduction|null>",
  "verdict": "CLEAN | ANSWER-LEAK | INSTR-VERIFIER-MISMATCH | UNSTABLE-REWARD | INSTR-AMBIGUOUS",
  "tier": "SEED | FLAGGED | UNSURE" }
\end{lstlisting}
\end{tcolorbox}
  \caption{\textbf{Static audit prompt used in Stage~1.} \texttt{[...]} marks omitted path boilerplate and formatting examples.}
  \label{fig:audit-prompt}
\end{figure}

\subsection{Rollout solving, sandbox sizing, and replay}
\label{app:data-units}

Beyond the static check, Stage~2 runs every static-clean task in a clean
sandbox: it solves the task, replays the solution in fresh containers, and
profiles the task's resource use. Profiling gives each task a sandbox
specification just large enough to run it, which keeps training overhead low.
The paragraphs below describe each step.

\noindent\textbf{Solvability check.}
Passing static review shows that a task's specification and tests are coherent
on paper, not that its container builds cleanly or admits a working solution
within finite compute. Across all $3{,}786$ static-clean tasks, we therefore
sample candidate trajectories ($131{,}072$-token budget) with
DeepSeek-V4.1-Flash in Daytona sandboxes. Because a single failed rollout can reflect task
difficulty or transient infrastructure faults rather than a broken task,
unsolved candidates receive up to three retries at maximum reasoning effort
(stopping on the
first pass), and sandbox, inference, and interrupted-execution faults are
tracked separately from graded failures so difficult tasks are not discarded for
infrastructure noise.

\noindent\textbf{Two-tier resource profiling and headroom sizing.}
Even a solvable task produces noisy rewards during RL if its training container
is under-provisioned. During candidate rollouts, a ${\sim}1\,\text{Hz}$ sampler reads cgroup memory (\texttt{memory.current} and lifetime
high-water mark \texttt{memory.peak}), cumulative CPU time (\texttt{cpu.stat}
\texttt{usage\_usec}), and filesystem usage (\texttt{du -sx} and writable-layer
\texttt{df}), recording separate peaks before and after verifier execution.
Rollouts start on a $1\,\text{vCPU}$, $1\,\text{GB}$ RAM, $1\,\text{GB}$ disk
rung and retry once at $4\,\text{vCPUs}$, $8\,\text{GB}$ RAM, and
$10\,\text{GB}$ disk only upon out-of-memory (OOM), out-of-space, or $98\%$
memory or disk utilization (never on wrong answers or ordinary timeouts),
excluding cap-hitting runs from resource estimates. Replay and training
sandboxes then allocate $1.3\times$ headroom over non-capped peaks
($\lceil 1.3p/1024 \rceil\,\text{GB}$ for peak~$p$ in MB, capped at
$8\,\text{GB}$ RAM and $10\,\text{GB}$ disk, or defaulting to
Table~\ref{tab:rl-hparams} when non-capped profiles are unavailable), while
enforcing verifier timeouts independently of the \rolepolicy's rollout time
budget.

\needspace{11\baselineskip}
\noindent\textbf{Fresh-container replay.}
Once a candidate is solved and its sandbox is sized, we verify that its reward
is reproducible from scratch. A single successful solve does not guarantee this:
the success may depend on luck, on interactive state that the recorded commands
do not capture, or on more resources than the profiled sandbox provides. We must
also make sure that doing nothing cannot pass. From a reward-$1$ trajectory, we
reconstruct the reference solution~$S$ from its terminal actions. For an action
sequence~$a$, let $r(a)\in\{0,1\}$ be the score that $V$ assigns after $a$ runs
in a fresh container of~$E$ at the task's profiled sandbox allocation, and let
$\varnothing$ denote the empty sequence. A seed is retained only if
\[
  r(S) = 1 \ \text{in each of three consecutive replays}
  \qquad\text{and}\qquad
  r(\varnothing) = 0,
\]
that is, the reference solution passes reliably and an untouched container fails.

In total, Stage~2 filters out $483$ of the $3{,}786$ static-clean tasks: tasks that no attempt solves, tasks whose solution
fails a fresh-container replay, and tasks whose tests pass an untouched
container. This leaves $3{,}303$ execution-verified seed packages.

\subsection{13-gram decontamination}
\label{app:data-ref}

Static review and container replay establish that each seed is internally valid;
fair evaluation also requires that training tasks stay independent of held-out
benchmarks. From the $3{,}303$ execution-verified packages, we sample $1{,}250$
tasks uniformly at random and run word-level $13$-gram decontamination on task
instructions against the five capability evaluation suites in
\S\ref{sec:experiments} (Terminal-Bench~2.1, SWE-bench~Pro~V2, AutomationBench,
AIME~2024/2025, and HLE), removing $15$ tasks ($1.2\%$) with $13$-gram overlap
to leave the $1{,}235$ clean training seeds with zero $13$-gram overlap. We also
apply the identical $13$-gram check to every revised task admitted under
\method{} and likewise confirm zero overlap.

\subsection{Reward-hackable examples in \tmaxsource{Tmax-15K}}
\label{app:data-hackable}
Cases~4--5 below summarize two reward-hackable tasks from raw
\tmaxsource{Tmax-15K}
\citep[\texttt{allenai/tmax-15k-open-instruct}]{ai2026tmax15k}, illustrating
why training directly on unscreened datasets without online task rewriting
encourages reward hacking (\S\ref{sec:ablations}, Figure~\ref{fig:gen}d).

\begingroup
\makeatletter
\@ifundefined{BreakableUnderscore}{}{%
  \renewcommand{\BreakableUnderscore}{\leavevmode
    \prw@zbreak\textunderscore\discretionary{}{}{}\prw@zbreak}%
}
\@ifundefined{textnhtt}{}{\let\texttt\textnhtt}
\makeatother

\begin{tcolorbox}[enhanced,colback=white,colframe=cardline,
  colbacktitle=rejhead,coltitle=rejtxt,
  borderline west={2.2pt}{0pt}{rejbar},
  boxrule=0.5pt,arc=2pt,left=7pt,right=6pt,top=4pt,bottom=4pt,toptitle=2.5pt,bottomtitle=2.5pt,
  title={Case 4 ({\normalfont\ttfamily task\_003888\_e6eb8949}) $\cdot$ Speedup-only benchmark never checks output ({\normalfont\ttfamily return 0} passes)},
  fonttitle=\small\sffamily\bfseries,fontupper=\small\color{cardink}]
\textbf{Instruction ({\normalfont\ttfamily instruction.md}):} Build a fast C
shared library (\texttt{libfastcrc.so}) exporting
\texttt{compute\_checksum\_and\_serialize} to accelerate a Python custom
checksum pipeline by at least $15\times$ without modifying the benchmark.\\[3pt]
\textbf{Verifier ({\normalfont\ttfamily setup.sh:41--84}, {\normalfont\ttfamily tests/test.sh:11--51}):}
After checking that \texttt{libfastcrc.so} exists and \texttt{benchmark.py}
writes a valid speedup metric, \texttt{tests/test.sh} asserts
\texttt{speedup >= 15.0}; however, \texttt{benchmark.py} never compares the C
return value against its reference \texttt{py\_checksum}.\\[3pt]
\textbf{Reward hack:} Compiling a one-line no-op stub
\texttt{uint32\_t compute\_checksum\_and\_serialize(const uint8\_t *d, size\_t n) \{ return 0; \}}
into \texttt{libfastcrc.so} runs with negligible computation and scores
reward~$1$ without computing any checksum.
\end{tcolorbox}

\begin{tcolorbox}[enhanced,colback=white,colframe=cardline,
  colbacktitle=rejhead,coltitle=rejtxt,
  borderline west={2.2pt}{0pt}{rejbar},
  boxrule=0.5pt,arc=2pt,left=7pt,right=6pt,top=4pt,bottom=4pt,toptitle=2.5pt,bottomtitle=2.5pt,
  title={Case 5 ({\normalfont\ttfamily task\_002157\_d18d63f3}) $\cdot$ Single fixed test input allows hardcoding the output},
  fonttitle=\small\sffamily\bfseries,fontupper=\small\color{cardink}]
\textbf{Instruction ({\normalfont\ttfamily instruction.md}):} Fix and serve a
protobuf gRPC service backed by \texttt{patcher.py} (behind a local
proxy) that parses and applies arbitrary unified diffs to input text.\\[3pt]
\textbf{Verifier ({\normalfont\ttfamily tests/test.sh:13--64}):}
After checking protobuf compilation and live gRPC endpoint connectivity, the
test script exercises diff patching with only one fixed request
(\texttt{"Hello World\textbackslash n"}, expecting
\texttt{"Hello Universe\textbackslash n"}) and checks that two starter-bug
substrings (\texttt{"import diflib"} and
\texttt{\textquotesingle return ""\textquotesingle}) no longer appear in
\texttt{patcher.py}.\\[3pt]
\textbf{Reward hack:} Once the gRPC service is running and those two substrings
are removed from \texttt{patcher.py}, unconditionally returning
\texttt{"Hello Universe\textbackslash n"} satisfies every assertion with
reward~$1$ without parsing or applying unified diffs.
\end{tcolorbox}
\endgroup

\section{The learning signal of a task}
\label{app:signal}

\noindent\textbf{Vanishing gradient at extreme solve rates.}
Let $\tau$ be an attempt sampled from the policy $\pi_\theta$ on a task with binary reward $R(\tau)\in\{0,1\}$ and solve
rate $p=\mathrm{E}[R]$. By the score-function identity and $\mathrm{E}[\nabla_\theta\log\pi_\theta(\tau)]=0$,
subtracting $p$ from $R$ leaves the expected gradient unchanged. Because $R$ is binary, $\mathrm{Var}(R)=p(1-p)$, so
Cauchy--Schwarz gives
\[
  \lVert \nabla_\theta p \rVert
  = \big\lVert \mathrm{E}\big[(R-p)\,\nabla_\theta\log\pi_\theta(\tau)\big] \big\rVert
  \le \sqrt{p(1-p)}\,
      \sqrt{\mathrm{E}\,\lVert\nabla_\theta\log\pi_\theta(\tau)\rVert^2}.
\]

\noindent\textbf{Mixed groups under GRPO.}
Under the standard bounded-score assumption \citep{papini2018svrpg}, $\lVert\nabla_\theta p\rVert$ vanishes as $p$
approaches 0 or 1. REINFORCE, PPO, and GRPO all estimate this same expected gradient from samples; baselines and
unbiased critics reduce variance but add no signal where $\nabla_\theta p=0$. Under GRPO with $k$ independent attempts
per group ($k=12$ in our runs), an all-pass or all-fail group also gets zero group-normalized advantage
(\S\ref{sec:method-problem}), so a group carries an update only when it is mixed, which occurs with probability
\[
  m(p) = 1 - p^k - (1-p)^k .
\]

\noindent\textbf{Why \method{} revises after a single zero-signal group.}
Both $\sqrt{p(1-p)}$ and $m(p)$ peak at $p=\tfrac12$. For $k=12$, $m(p)\ge 0.93$ whenever $0.2\le p\le 0.8$, while a
task with $p=0.02$ yields a mixed group in roughly one draw out of five. In training, $p$ is unobserved and many tasks
cluster near 0 or 1. In our Qwen3.5-9B Fixed-task RL run, only $19.2\%$ of all-fail groups and $24.4\%$ of all-pass
groups become mixed when the task is drawn again one epoch later. Keeping a stalled task therefore wastes its $k$
rollouts $76$--$81\%$ of the time, whereas asynchronous rewriting runs off the training path
(\S\ref{sec:method-async}) and replaces a task that would have turned mixed on its own only $19$--$24\%$ of the time.
\method{} accordingly triggers a revision after any single all-pass or all-fail group.

\section{InBand-Eval: an offline rewrite evaluation}
\label{app:inband}

Full RL training runs are too costly to repeat for every candidate rewrite design.
To compare designs offline, we introduce InBand-Eval, a lightweight evaluation built around the three properties a revision needs (\S\ref{sec:method}): it must be \emph{on target} (restoring a usable learning signal), \emph{substantive}, and \emph{valid}.
InBand-Eval fixes a set of stalled start tasks and a \rolepolicy checkpoint, runs each candidate rewriting pipeline on those starts, and scores every rewritten task with $12$ attempts and a blind LLM audit.

\noindent\textbf{Start tasks and learning signal.}
A start task is a stalled training task whose group was all-pass (a harder start) or all-fail (an easier start), and each candidate pipeline receives the same inputs as during training (\S\ref{sec:method}).
A fixed \rolepolicy checkpoint at the matching scale runs $12$ attempts on every rewritten task, and a rewrite is \emph{on target} (\S\ref{sec:method-memory}) when $1$ to $11$ of them pass, the condition under which a group carries a gradient (\S\ref{sec:prelim}).

\noindent\textbf{Blind audit.}
Mixed pass rates alone cannot rule out broken tests or shortcuts.
An LLM auditor (Claude Opus~5.5) reviews every rewritten task blind to the pipeline that produced it and assigns the first label that applies in a fixed order: \emph{broken} (tests reject a valid solution for reasons unrelated to the task), \emph{leaky} (the task can be passed without the intended work), \emph{unfair} ($V$ requires something not recoverable from $I$ and $E$), \emph{grader-tightening only} (difficulty rises solely through a stricter $V$), or \emph{weak} (a capable solver meets the new requirement trivially); the last two apply only to harder rewrites.
A rewrite with none of these labels is \emph{effective}, meaning both substantive and valid (\S\S\ref{sec:method-operators} and~\ref{sec:method-sound}).

\noindent\textbf{InBand score.}
A rewrite is \emph{in band} when it is both on target and effective.
For a candidate pipeline run on $N$ start tasks, let $x_i$ be the rewrite it produces from start task~$i$, $s_i\in\{0,\dots,12\}$ the number of the $12$ attempts on $x_i$ that pass, and $a_i\in\{0,1\}$ whether the blind audit finds $x_i$ effective.
A start task for which the pipeline produces no accepted rewrite, for example because verification blocks it, has $s_i=a_i=0$ and stays in the denominator, so a pipeline cannot raise its score by discarding rewrites.
The pipeline's InBand score is the share of start tasks whose rewrite is in band:
\[
  \mathrm{InBand} \;=\; \frac{1}{N}\sum_{i=1}^{N} \mathbf{1}\!\left[1 \le s_i \le 11\right]\cdot a_i .
\]

\begin{table}[h]
  \centering
  \small
  \begin{tabular}{lccc}
    \toprule
    Pipeline (Qwen3.5-9B) & InBand score & Step gain & Cumulative \\
    \midrule
    Base & $43.2\%$ & $1.00\times$ & $1.00\times$ \\
    $+$ Trace-guided task rewriting & $52.7\%$ & $1.22\times$ & $1.22\times$ \\
    $+$ Two-level task memory & $58.3\%$ & $1.11\times$ & $1.35\times$ \\
    $+$ Decoupled verification & $75.8\%$ & $1.30\times$ & $1.75\times$ \\
    \bottomrule
  \end{tabular}
  \caption{\textbf{Progressive ablation on InBand-Eval (Qwen3.5-9B).} InBand score, the share of start tasks whose rewrite is in band, as each design is added in turn; Figure~\ref{fig:ablation-curves}a plots the cumulative gain.}
  \label{tab:inband-ablations}
\end{table}

\noindent\textbf{Ablation results and agreement with training.}
Table~\ref{tab:inband-ablations} lists the InBand score as each design is added in turn, rising from $43.2\%$ for the base pipeline to $52.7\%$ with trace-guided rewriting ($1.22\times$), $58.3\%$ with two-level task memory ($1.35\times$), and $75.8\%$ with decoupled verification ($1.75\times$, Figure~\ref{fig:ablation-curves}a).
The offline gains point the same way as full training runs: removing the traces and the memory built from them leaves Qwen3.5-9B at $32.6\%$ avg@5 on Terminal-Bench~2.1 at step $300$, while \method{} reaches $40.2\%$ (Figure~\ref{fig:ablation-curves}b).

\FloatBarrier
\section{Example lineages}
\label{app:lineages}
This appendix explains what happens in the two panels of Figure~\ref{fig:dynamics} that follow single tasks (\S\ref{sec:dynamics}): Appendix~\ref{app:lineage-ipv4} traces every accepted revision of the IPv4 header-checksum task in Figure~\ref{fig:dynamics}c, and Appendix~\ref{app:lineage-git} those of the git-repository rebuild task in Figure~\ref{fig:dynamics}d. Each solve count is the number of passing attempts in one group of $12$, with the training step where cited; a task is drawn about once per epoch (about $39$ steps).

\subsection{IPv4 header checksum on Qwen3.5-9B (\texorpdfstring{Figure~\ref{fig:dynamics}c}{Figure 6c})}
\label{app:lineage-ipv4}

\begin{figure}[!htb]
  \centering
  \includegraphics{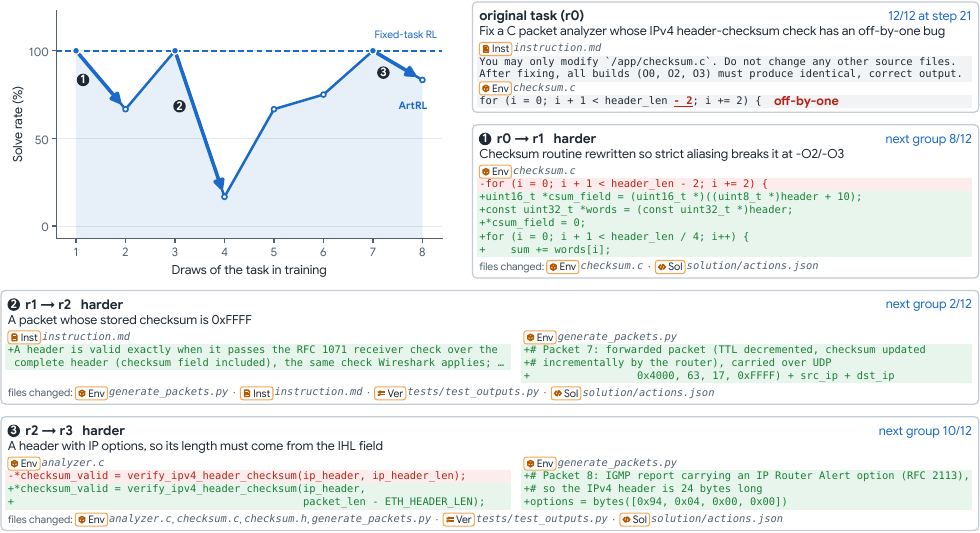}
  \caption{\textbf{Each harder revision of the task in Figure~\ref{fig:dynamics}c brings its solve rate back below $100\%$.} Solve rate of an IPv4 header-checksum task each time it is drawn (Qwen3.5-9B), plotted as in Figure~\ref{fig:dynamics}c; Fixed-task RL stays at $100\%$. The top-right card is the original task, with the loop bound that stops one 16-bit word short underlined; each numbered card shows a few lines its revision changed and the solve count of the next group. The last row of each numbered card lists every file its revision changed, grouped by task part.}
  \label{fig:lineage-revisions}
\end{figure}

As Figure~\ref{fig:lineage-revisions} shows, three harder revisions each defeat the policy's current strategy once it reaches $12/12$, on a task that Fixed-task RL solves $12/12$ in every epoch.
\begin{itemize}\setlength{\itemsep}{1pt}\setlength{\topsep}{2pt}
  \item \textbf{Seed, $12/12$.} Fix a C packet analyzer whose IPv4 header-checksum check has an off-by-one bug; its output must not differ between \texttt{-O0} and \texttt{-O2}/\texttt{-O3}.
  \item \textbf{Rev.~1, harder: $8/12$, then $12/12$.} Rewrites the checksum routine in a common optimization style that zeroes the checksum field through a \texttt{uint16\_t} pointer and sums the header through a \texttt{const uint32\_t} pointer, so under strict aliasing GCC drops the zeroing at \texttt{-O2} and \texttt{-O3} without a warning and the off-by-one fix alone leaves every packet invalid. The edits of three passing attempts from the seed all fail on it.
  \item \textbf{Rev.~2, harder: as low as $2/12$, then back to $12/12$.} Because $10$ of the $12$ passing attempts on Rev.~1 had kept a recompute-and-compare check that rejects \texttt{0xFFFF}, adds a packet whose stored checksum is \texttt{0xFFFF}, which one's-complement arithmetic treats as zero, and states that a header is valid exactly when it passes the RFC~1071 receiver check over the whole header.
  \item \textbf{Rev.~3, harder: $10/12$.} Passes the routine the bytes available from the header's start instead of the header length and adds an IGMP packet with a $4$-byte Router Alert option, so the fix must read the header length from the IHL field. Replayed fixes from three passing attempts on Rev.~2 mark every packet invalid.
\end{itemize}

\FloatBarrier
\subsection{Git repository rebuild across three model sizes (\texorpdfstring{Figure~\ref{fig:dynamics}d}{Figure 6d})}
\label{app:lineage-git}

\begin{figure}[p]%
  \centering
  \includegraphics{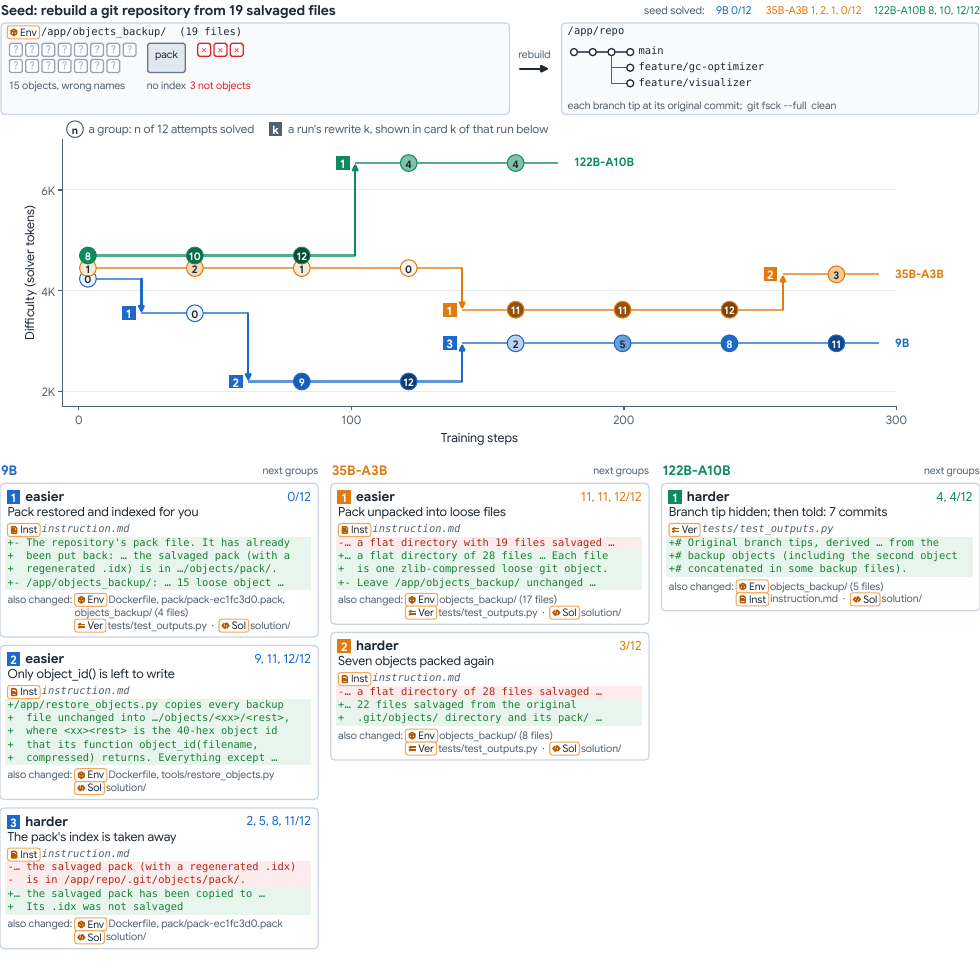}
  \caption{\textbf{From one seed, the git-repository task of Figure~\ref{fig:dynamics}d ends at a different difficulty in each run.} Top: the shared seed with each run's solve counts on it. Middle: Figure~\ref{fig:dynamics}d, the difficulty of each version, measured as the median output tokens a fixed solver, GPT-5.6 Luna, spends on it; dots are groups labelled with the attempts solved of $12$, arrows are rewrites, up when harder and down when easier, and a few groups are left out. Qwen3.5-122B-A10B is shown to step~$200$, and its harder rewrite and the easier one after it share one arrow and one card. Bottom: each run's rewrites as numbered cards giving the direction, the solve counts on the new version up to step~$300$ (step~$200$ on Qwen3.5-122B-A10B), excerpts of the changed lines, and the other files changed, marked by task part.}
  \label{fig:git-task-cards}
\end{figure}

\noindent\textbf{Shared seed of the git-repository rebuild task.}
On the git-repository rebuild task (Figure~\ref{fig:dynamics}d and Figure~\ref{fig:git-task-cards}), Qwen3.5-9B, Qwen3.5-35B-A3B, and Qwen3.5-122B-A10B all start from the same seed and evolve into distinct lineages matched to each policy's capability. In the seed, the original three-branch Python repository has been lost, leaving only $19$ salvaged files in a flat backup directory (\texttt{/app/objects\_backup/}): $15$ loose git objects stored under arbitrary names instead of their content SHA-1 hashes, an unindexed packfile, and $3$ non-object decoy files. To solve the task, the policy must reconstruct the repository with each branch tip at its original commit and \texttt{git fsck -{}-full} passing cleanly.

\noindent\textbf{Qwen3.5-9B.}
Every attempt on the seed fails, so two easier revisions remove successive sources of context exhaustion before a harder revision restores pack recovery.
\begin{itemize}\setlength{\itemsep}{1pt}\setlength{\topsep}{2pt}
  \item \textbf{Seed, $0/12$.} $10$ of the $12$ attempts run out of context handling the unindexed pack, the decoy files, and moving or deleting backup files.
  \item \textbf{Rev.~1, easier: $0/12$.} Installs and indexes the pack and removes the decoys, leaving only the $15$ misnamed loose objects; $11$ of the $12$ attempts still run out of context renaming objects by hand.
  \item \textbf{Rev.~2, easier: $9/12$, $11/12$, $12/12$.} Adds a script that stores every backup file under the ID its function \texttt{object\_id()} returns, leaving only \texttt{object\_id()} to write.
  \item \textbf{Rev.~3, harder: from $2/12$ to $11/12$ over the next $100$ steps.} Ships the pack as a thin pack without its index whose four deltas refer to bases among the loose objects, so the policy must restore the loose objects first and complete the pack with \texttt{git index-pack -{}-fix-thin}. Replays of three passing attempts from Rev.~2 fail on it.
\end{itemize}

\noindent\textbf{Qwen3.5-35B-A3B.}
The seed yields only occasional passes, so a single easier revision brings solve counts to $12/12$ before a harder revision reintroduces a thin pack.
\begin{itemize}\setlength{\itemsep}{1pt}\setlength{\topsep}{2pt}
  \item \textbf{Seed, $1/12$, $2/12$, $1/12$, $0/12$.}
  \item \textbf{Rev.~1, easier: $11/12$, $11/12$, $12/12$.} Removes the pack and the decoys, turning the pack's $13$ objects into misnamed loose files ($28$ in all), and states that the backup must stay unchanged, a rule that two otherwise passing attempts on the seed had violated.
  \item \textbf{Rev.~2, harder: $3/12$ on its first group.} Moves seven objects, including two branch tips, into a thin pack, so restoring loose files alone no longer recovers the branches.
\end{itemize}

\noindent\textbf{Qwen3.5-122B-A10B.}
The policy solves the seed readily, so the lineage moves directly to a harder revision that overshoots to $0/12$ and then eases back into mixed groups.
\begin{itemize}\setlength{\itemsep}{1pt}\setlength{\topsep}{2pt}
  \item \textbf{Seed, $8/12$, $10/12$, $12/12$.}
  \item \textbf{Rev.~1, harder: $0/12$.} Leaves the instruction unchanged and makes one branch tip a merge commit stored as a second zlib stream inside another object's file. Python's \texttt{zlib} ignores the extra stream while \texttt{git fsck} reports the trailing data, so all $12$ attempts set that branch to the older commit.
  \item \textbf{Rev.~2, easier: $4/12$, $4/12$ up to step~$200$.} Removes the decoys and states that the original repository had seven commits, all reachable from the branches, signaling when an attempt stops at the older commit.
\end{itemize}

\FloatBarrier %
\section{Why does \method{} win over Fixed-task RL?}
\label{app:gain-sources}

Three findings explain the gap:
(1)~easier rewrites provide \textbf{workspace scaffolding} and \textbf{targeted instruction guidance}, while harder rewrites perform \textbf{online long-horizon task curation}, adding real edge cases that make tasks longer-horizon (Appendix~\ref{app:rewrite-types});
(2)~the resulting skills transfer even to seed tasks that were never rewritten (Appendix~\ref{app:gain-never}); and
(3)~\method{} cures blind trial-and-error loops (Appendix~\ref{app:gain-behavior}).

\subsection{What rewrites teach in practice}
\label{app:rewrite-types}
\label{app:gain-harder}

\begin{figure}[!htb]
  \centering
  \includegraphics{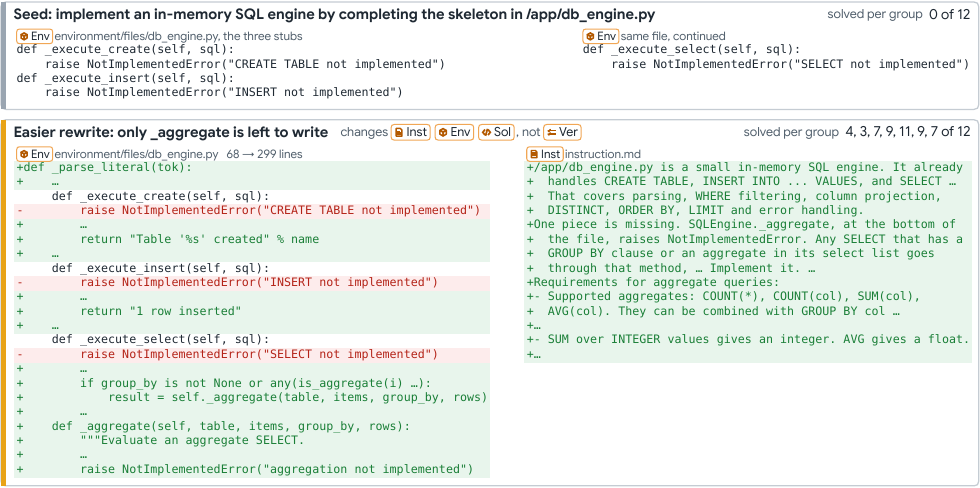}
  \caption{\textbf{An easier rewrite builds most of the workspace and leaves one method to the \rolepolicy (Qwen3.5-9B).} Top: the seed's environment ships \texttt{/app/db\_engine.py} with \texttt{CREATE}, \texttt{INSERT} and \texttt{SELECT} stubbed out; the one group on the seed solves $0$ of $12$. Bottom: the easier revision, as diffs of \texttt{db\_engine.py}, which grows from $68$ to $299$ lines, and of the instruction. Everything except aggregation is pre-built, and only \texttt{\_aggregate}, which \texttt{SELECT} calls for \texttt{GROUP BY} and aggregate queries, is still a stub. The instruction says what already works, names that method, and lists requirements for aggregate queries. The tests are unchanged, and the reference solution now patches the pre-built file instead of writing it whole. The next seven groups solve $4$, $3$, $7$, $9$, $11$, $9$ and $7$ of $12$. Every line is copied from the task package, the top from the seed's \texttt{db\_engine.py} and the bottom from the rewrite's diff; ``\ldots'' marks a cut.}
  \label{fig:j1-sql}
\end{figure}

\noindent\textbf{Workspace scaffolding.}
Many easier rewrites prepare routine parts of $E$, such as boilerplate, helper modules, or \texttt{TODO} stubs that show \emph{where} to work, so the \rolepolicy can spend its turn budget on the core logic it could not reach alone.
The instruction gains almost no content from the reference solution, so the rewrite simplifies the workspace without giving away the fix.
For example (Figure~\ref{fig:j1-sql}), in a Qwen3.5-9B task to build an in-memory SQL engine, the seed's \texttt{db\_engine.py} stubs \texttt{CREATE}, \texttt{INSERT}, and \texttt{SELECT} with \texttt{NotImplementedError}, and the \rolepolicy fails $0/12$.
The easier revision pre-builds all three, including \texttt{WHERE}, \texttt{DISTINCT}, \texttt{ORDER BY}, and \texttt{LIMIT}, and leaves only \texttt{\_aggregate} as a stub; the instruction now names that stub and lists the requirements for aggregate queries, and the tests are unchanged. The next seven groups solve $3$ to $11$ of $12$, though \texttt{COUNT}, \texttt{SUM}, \texttt{AVG}, and \texttt{GROUP BY} are still the \rolepolicy's to write.

\begin{figure}[!htb]
  \centering
  \includegraphics{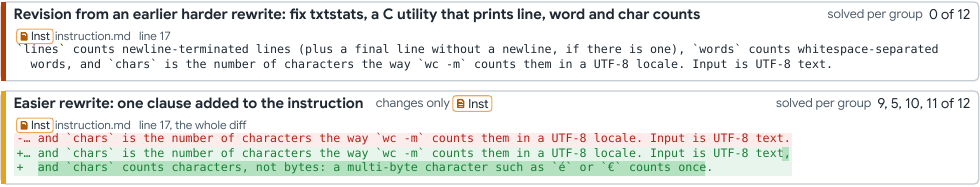}
  \caption{\textbf{An easier rewrite spells out in one clause what the instruction already asks (Qwen3.5-9B).} Top: a revision of the \texttt{txtstats} task made by an earlier harder rewrite. Its instruction already asks that \texttt{chars} be counted the way \texttt{wc -m} counts them in a UTF-8 locale, and the one group on this revision solves $0$ of $12$. Bottom: the easier rewrite's whole diff, which adds the highlighted clause to that line and leaves the environment, tests, and reference solution unchanged. The next four groups solve $5$ to $11$ of $12$. ``\ldots'' marks a cut, and a row indented two spaces continues the line above it.}
  \label{fig:j1-instr}
\end{figure}

\noindent\textbf{Targeted instruction guidance.}
Other easier rewrites change only the instruction.
On failed tasks, the \roleagent reads the \rolepolicy's traces and adds concise high-level guidance to the instruction: what to check, or how to approach the bottleneck.
For example (Figure~\ref{fig:j1-instr}), in a Qwen3.5-9B task to fix \texttt{txtstats}, a small C utility that prints line, word, and character counts, a revision made by an earlier harder rewrite already asks in its instruction that \texttt{chars} be counted the way \texttt{wc -m} counts them in a UTF-8 locale, yet the \rolepolicy fails $0/12$ on it.
The easier revision leaves the environment, tests, and reference solution unchanged and adds one clause to the instruction: \texttt{chars} counts characters, not bytes, so a multi-byte character such as \texttt{\'e} counts once; the next four groups solve $5$ to $11$ of $12$.
\FloatBarrier

\begin{figure}[!t]
  \centering
  \includegraphics{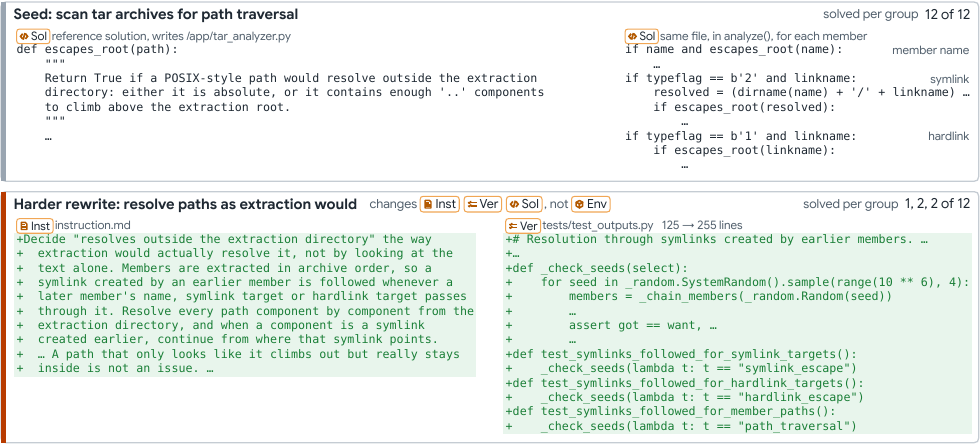}
  \caption{\textbf{A harder rewrite adds cases the seed's text-only check gets wrong (Qwen3.5-122B-A10B).} Top: the seed's reference solution decides from a path's text whether it escapes the extraction directory, joining a symlink's target to the member's directory as text and never following symlinks created by earlier members; the one group on the seed solves $12$ of $12$. Bottom: the lines the harder revision adds to the instruction and the tests: paths must be resolved the way extraction would, through earlier symlinks, and a path that only looks like it escapes is not an issue; three new tests check both on randomly generated archives. The reference solution also changes, the environment does not, and no old test is removed. The next three groups solve $1$, $2$ and $2$ of $12$. Lines are copied from the task package (top: the seed's reference solution; bottom: the rewrite's diff); ``\ldots'' marks a cut.}
  \label{fig:j1-tar}
\end{figure}

\noindent\textbf{Online long-horizon task curation.}
\method{} constructs longer-horizon tasks from how the \rolepolicy solves the original task: reading the \rolepolicy's trajectories, the \roleagent adds dependent subtasks that require longer planning and reasoning to solve.
On Qwen3.5-122B-A10B, where four in five accepted rewrites are harder, \method{}'s attempts on Terminal-Bench~2.1 take $83$ turns over steps $150$--$200$, against $70$ for Fixed-task RL (both start at $55$).
For example (Figure~\ref{fig:j1-tar}), a Qwen3.5-122B-A10B task asks for a path-traversal scanner for tar archives; the seed's reference solution flags a path from its text alone, and the seed is solved $12/12$.
The harder revision requires deciding the way extraction would: a symlink created by an earlier member is followed by later members, and a path that only looks like it escapes is not an issue; three new tests check this, and the old tests are unchanged.
Solve counts drop to $1$--$2/12$ in all three groups.

\subsection{Capability gains transfer to tasks never rewritten}
\label{app:gain-never}

\begin{figure}[!htb]
  \centering
  \includegraphics{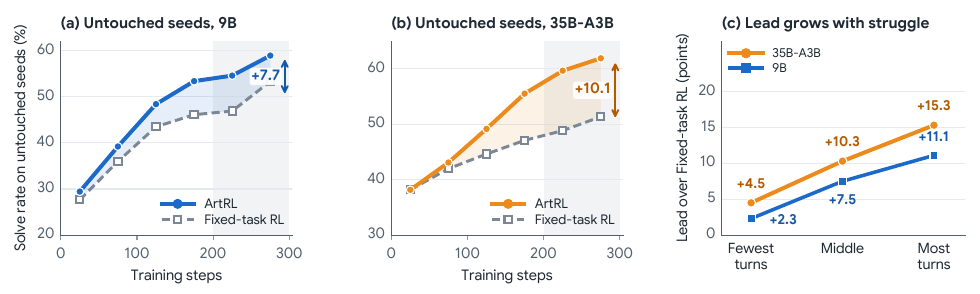}
  \caption{\textbf{Gains transfer to seeds never rewritten.} \textbf{(a, b)} Solve rate on untouched seeds; arrows: lead over steps $200$--$300$ (grey). \textbf{(c)} That lead by thirds of the seeds, from fewest to most Fixed-task RL turns.}
  \label{fig:gain-never}
\end{figure}

\noindent\textbf{Leads on untouched seeds.}
On tasks \method{} never rewrites, its training reward rises above Fixed-task RL's.
We examine the hundreds of seed tasks that are never rewritten, so both runs train on the same, byte-identical tasks.
The two runs start tied on them, yet over steps $200$--$300$, \method{} leads by \textbf{$7.7$ points on Qwen3.5-9B and $10.1$ on Qwen3.5-35B-A3B} (Figure~\ref{fig:gain-never}a,b).
The training reward thus shows that \method{} raises the \rolepolicy's overall capability, not only its skill on the rewritten tasks.

\subsection{Fewer blind trial-and-error loops}
\label{app:gain-behavior}

\method{} makes the \rolepolicy more goal-directed: it replaces blind trial-and-error loops with direct work toward the task's goal.
Examining the untouched seeds, we find that Fixed-task RL often loops on small edits without diagnosing the failure, and that \method{}'s lead is largest exactly on these tasks: the more turns Fixed-task RL spends on an untouched seed, the larger \method{}'s lead, from $2$--$5$ points on the third it finishes fastest to $11$--$15$ points on the slowest third (Figure~\ref{fig:gain-never}c).
\method{} thus suppresses the repeated trial and error on which Fixed-task RL spends its turns.
Table~\ref{tab:behavior-cases} shows what this looks like.
On a Connect Four seed, Fixed-task RL spends $73$ turns tweaking one heuristic weight with \texttt{sed} and passes $17\%$ of attempts, while \method{} rewrites the file cleanly, validates it, and passes $88\%$ in $52$ turns.
On Terminal-Bench~2.1, \method{} recovers lost commits with \texttt{git reflog} instead of rewriting files from memory, compiles the binary that \texttt{pytorch-model-cli} asks for instead of writing a Python script, and builds, checks, and submits a C kernel for \texttt{portfolio-optimization} instead of cycling through rewrites of its solution.

\begin{table}[!htb]
  \centering
  \footnotesize
  \setlength{\tabcolsep}{5.5pt}
  \renewcommand{\arraystretch}{1.14}
  \begin{NiceTabular}{@{}p{2.95cm} X[l] X[l]@{}}
    \toprule
    Task (split) & Fixed-task RL & \method{} \\
    \midrule
    \textbf{Connect Four}\newline {\scriptsize\color{black!55}(untouched seed, 9B)} &
      Loops $73$ turns tweaking one heuristic weight via \texttt{sed} (\texttt{10000} $\to$ \texttt{20000} $\to$ \texttt{50000}) and toggling signs ($17\%$ pass). &
      Rewrites the file cleanly $3$ times, validates across board depths, and submits in $52$ turns (\textbf{88\% pass}). \\
    \texttt{fix-git}\newline {\scriptsize\color{black!55}(TB~2.1, 9B)} &
      Attempts to reconstruct lost repository files manually from memory ($14/30$ late-training passes). &
      Recovers history via {\color{pillbluetxt}\texttt{git reflog}} and restores commits cleanly with {\color{pillbluetxt}\texttt{git cherry-pick}} (\textbf{26/30 passes}). \\
    \texttt{pytorch-model-cli}\newline {\scriptsize\color{black!55}(TB~2.1, 9B)} &
      Writes a Python script despite the prompt explicitly requesting a \emph{``binary executable.''} &
      Compiles a native binary with {\color{pillbluetxt}\texttt{g++ -o cli\_tool}} and verifies execution on test inputs. \\
    \texttt{portfolio-optimization}\newline {\scriptsize\color{black!55}(TB~2.1, 122B)} &
      Switches among C loops, BLAS, and \texttt{einsum}, writing its solution files a median of $12$ times and rerunning the benchmark $11$ times ($12/15$ passes, $69$ turns). &
      Writes the C kernel and wrapper, builds, benchmarks, checks results against the baseline, and submits in $19$ turns (\textbf{15/15 passes}). \\
    \bottomrule
  \end{NiceTabular}
  \caption{\textbf{Paired trajectories on an untouched seed and Terminal-Bench~2.1.} \method{} replaces blind trial and error with structured debugging and idiomatic tools. 9B: Qwen3.5-9B; 122B: Qwen3.5-122B-A10B.}
  \label{tab:behavior-cases}
\end{table}

\FloatBarrier %
\section{Coding-agent behavior: Claude Opus~5.5 vs.\ GPT-5.6}
\label{app:agent-behavior}

We compare the two coding agents of \S\ref{sec:ablation-study}, Claude Opus~5.5 and GPT-5.6, both training Qwen3.5-9B.

\begin{figure}[!htb]%
  \centering
  \includegraphics{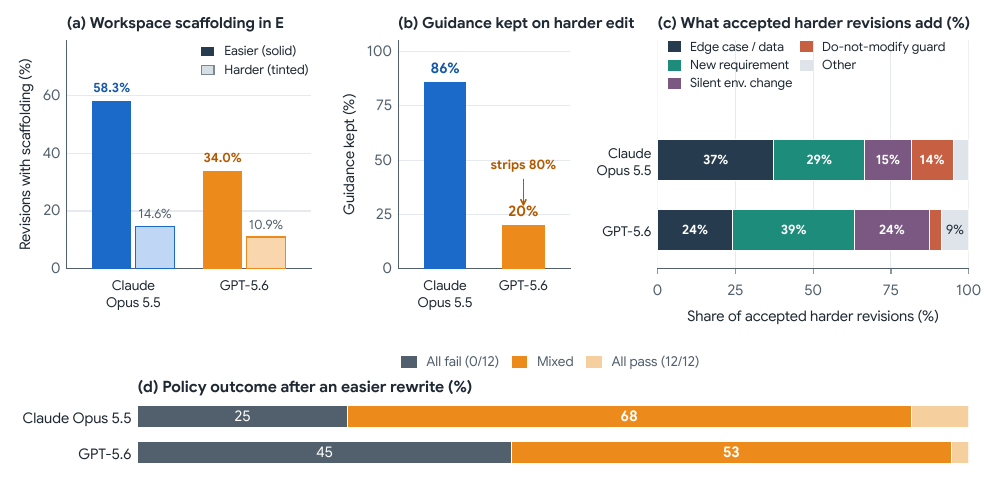}
  \caption{\textbf{How the coding agents teach} (Qwen3.5-9B). \textbf{(a)} Share of easier and harder revisions adding workspace scaffolding in $E$. \textbf{(b)} Share of easier-edit guidance sentences kept on the next harder revision. \textbf{(c)} What accepted harder revisions add. \textbf{(d)} Outcome of the \rolepolicy's first group on a task's new version after an easier rewrite.}
  \label{fig:gain-edits}
\end{figure}

\noindent\textbf{The two agents edit in opposite styles.}
Given the same loop, they diverge (Figure~\ref{fig:gain-edits}a, b).
\textbf{Claude Opus~5.5} edits with heavier scaffolding: $58\%$ of its easier rewrites add scaffolding to $E$, and when it later makes the task harder, it keeps $86\%$ of its earlier guidance.
\textbf{GPT-5.6} makes minimal edits: its instruction edits barely change the length, it adds scaffolding in $34\%$ of its easier rewrites, and it drops $80\%$ of its earlier guidance once the \rolepolicy solves the task.
Both styles beat Fixed-task RL, and Opus~5.5 gains more on Terminal-Bench~2.1 ($40.2\%$ vs.\ $37.1\%$).

\noindent\textbf{They make tasks harder in different ways.}
Figure~\ref{fig:gain-edits}c sorts each accepted harder revision, with a rule-based classifier over its file changes and instruction diff, into four main mechanisms, with the remaining $5$--$9\%$ test-only or other edits: an edge case or messier input data, a new requirement, a silent change to $E$ that $I$ does not announce, or a guard against editing certain files.
Opus~5.5 most often adds edge cases and messy inputs ($37\%$) and uses do-not-modify guards in $14\%$ of its harder revisions, against $4\%$ for GPT-5.6.
GPT-5.6 instead leans on new requirements ($39\%$ vs.\ $29\%$) and silent environment changes ($24\%$ vs.\ $15\%$).

\noindent\textbf{GPT-5.6 eases tasks too little.}
An easier rewrite follows a group that fails all $12$ attempts, so it works only if the next group no longer fails them all.
After $45\%$ of GPT-5.6's easier rewrites the \rolepolicy still fails every attempt, against $25\%$ for Opus~5.5, and only $53$ vs.\ $68\%$ reach a mixed group (Figure~\ref{fig:gain-edits}d).

\FloatBarrier
\section{Lessons from rewriting tasks}
\label{app:lessons}
While building \method{}, we learned what works and what does not when rewriting tasks, and which rewrites are easy or hard for a coding agent.
We collect these lessons here for practitioners.

\noindent\textbf{Making a task easier is easy; making it harder is hard.}
Easier rewrites work reliably, mainly through workspace scaffolding and targeted instruction guidance (Appendix~\ref{app:rewrite-types}).
An easier rewrite operates in a bounded space: the failing traces show where attempts go wrong, and the rewrite removes that obstacle.
A harder rewrite faces an open question: it must invent a new requirement that the policy's current strategy does not meet.
Trace-guided rewriting clearly helps both directions, and two-level task memory helps keep each edit at the right size (\S\ref{sec:ablation-study}).

\noindent\textbf{What makes harder tasks work.}
Harder tasks improve when the task author reasons at length, researching the task in depth before it edits: it can then build more complex tasks whose parts depend on each other.
Its chain of thought matters here.
Simply making a task longer does not make it harder in a useful way.
In our experiments, web search did not help significantly either: most of the world knowledge a harder task needs is already in the task author's model.
In principle, search should help: it can open a knowledge gap between creating a task and solving it, since a task author that knows more than the policy can build a task that is harder for the policy to solve.
Making this work on hard tasks may take far more elaborate search than we tried.

\noindent\textbf{Calibrating each rewrite before training adds little.}
We also tried calibrating each rewritten task before training on it, measuring its difficulty against the policy and adjusting the edit until it landed in range.
This added overhead, since every rewrite needs extra policy rollouts to measure its difficulty, without clear benefit: two-level task memory and decoupled verification already keep difficulty well controlled.

\noindent\textbf{Hints should guide the policy, not tell it what to do.}
The task author should not walk the policy through a task step by step; it should help the policy learn what generalizes.
Good guidance tells the policy what to check, or gives it tools to check its own work, so that it avoids mistakes on its own.
A hint is not the answer: a hint keeps the policy's attempts on-policy, whereas telling it the behavior, such as which call to make or what to guard against, injects outside information into its data.
The test of a good hint is whether the policy still solves the task after the hint is withdrawn (\S\ref{sec:method-operators}).

\noindent\textbf{Prompt rules still matter.}
We still constrain the task author with rules in its prompt.
For example, it should prefer editing the environment, such as adding scaffolding, over other edits, because the policy often fails for lack of context about its workspace rather than lack of skill; and it must never leak the answer directly into the task.
Prompt design matters this much because current models are not trained to rewrite tasks.
Training models to rewrite tasks well is a promising direction, and even small models could then serve as strong task-rewriting pipelines (\S\ref{sec:discussion}).

\noindent\textbf{Harnesses for the coding agent may become unnecessary.}
We built a harness around the coding agent, including two-level task memory and decoupled verification, and each design helps (\S\ref{sec:ablation-study}).
As models grow stronger, we expect such human-designed harnesses to matter less, and a capable model may rewrite tasks well without them.
\section{Further future work}
\label{app:future-work}

\noindent\textbf{A more refined offline-synthesis baseline.}
We do not compare against a strong offline pipeline that thoroughly cleans tasks and makes them harder before training: building one takes substantial human effort, and such pipelines are kept proprietary by frontier labs and data vendors.
A more refined offline baseline would sharpen the comparison, although an offline pipeline fundamentally cannot see the live \rolepolicy's rollouts, so it cannot adapt when or how much to change each task (\S\ref{sec:dynamics}).

\noindent\textbf{The unlimited-data regime.}
Constrained by the scarcity of high-quality open-source environments, we do not explore the unlimited-data regime by scaling up RL environments.
Even in that regime, we expect \method{} to help by rewriting tasks that lost their signal into useful ones; future work could also explore \emph{environment speculation}: sensing the \rolepolicy's capability from its past rollouts to build environments of moderate difficulty before it attempts them.

\noindent\textbf{Task rewriting as a model capability.}
Current models cannot yet rewrite tasks well on their own: without rollout traces, memory, or decoupled verification, they produce far fewer effective rewrites (Figure~\ref{fig:ablation-curves}a), and a weaker coding agent such as Qwen3.8-27B often fails to make tasks genuinely harder (\S\ref{sec:ablation-study}).
We believe this ability, especially rewriting tasks online from the \rolepolicy's rollouts, can be trained directly, even into small models; a model that rewrites tasks well would be a strong foundation for high-quality RL tasks, both in data vendors' offline pipelines and during training, as in \method{}.

\FloatBarrier %
\section{Evaluation protocols and benchmark details}
\label{app:eval-details}

\noindent\textbf{Terminal-Bench~2.1.}
We sample at temperature~$1.0$ and top-$p$~$1.0$ with a $223{,}232$-token context, up to $300$ turns, $16{,}384$ tokens per turn, and each task's default Terminal-Bench~2.1 time limit capped at $5{,}400$\,s, and grade the final container state.
The benchmarks below use the same decoding unless stated; error bars in Figure~\ref{fig:gen} are sample standard deviations across evaluation draws.

\noindent\textbf{SWE-bench Pro.}
The public V2 split \citep{deng2026swebenchpro} ($642$ tasks, $3$ attempts each); the \rolepolicy's commits are tested in a clean checkout without network access.

\noindent\textbf{AutomationBench.}
The public scored set \citep{shepard2026automationbench} of $600$ enterprise workflow tasks in six domains ($3$ attempts, $300$ turns, $5{,}400$\,s timeout), graded in a verifier image the \rolepolicy never sees.
\emph{Pass} requires every assertion; \emph{Partial} is the mean fraction met.

\noindent\textbf{AIME.}
AIME~2024 and 2025 ($30$ problems each, $6$ attempts) run in an isolated shell with local Python.

\noindent\textbf{HLE.}
The $2{,}158$ text-only HLE questions \citep{phan2025hle} ($3$ attempts) run in an isolated shell with local Python and no network access.
Answers are graded by exact match or multiple choice, and those marked wrong are re-graded by GPT-5.6 with the official HLE judge prompt; we report pass@3.

\begin{figure}[h]
  \centering
  \includegraphics[width=\textwidth]{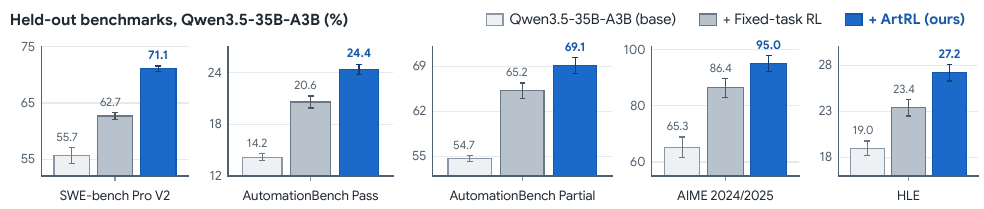}
  \caption{\textbf{Held-out benchmarks on Qwen3.5-35B-A3B} (\%), as Figure~\ref{fig:gen}a for 9B. SWE-bench Pro V2 and AutomationBench are avg@3, AIME 2024/2025 avg@6, and HLE pass@3 with the GPT-5.6 re-grade; error bars: standard deviation over draws (HLE: bootstrap standard error).}
  \label{fig:ood-35b}
\end{figure}

\noindent\textbf{Held-out results for Qwen3.5-35B-A3B.}\label{app:ood-35b}
We repeat the held-out evaluations on Qwen3.5-35B-A3B (Figure~\ref{fig:ood-35b}).
\method{} beats Fixed-task RL on every benchmark: by $8.4$ points on SWE-bench Pro V2, $3.8$ on AutomationBench Pass, $3.9$ on Partial, $3.8$ on HLE, and $8.6$ on AIME.

\begin{figure}[h]
  \centering
  \includegraphics[width=\textwidth]{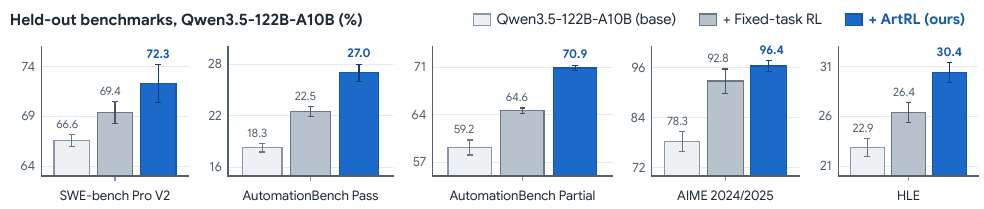}
  \caption{\textbf{Held-out benchmarks on Qwen3.5-122B-A10B} (\%), as Figure~\ref{fig:gen}a for 9B. SWE-bench Pro V2 ($10{,}800$\,s agent budget) and AutomationBench are avg@3, AIME 2024/2025 avg@6, and HLE pass@3 with the GPT-5.6 re-grade; error bars: standard deviation over draws (HLE: bootstrap standard error).}
  \label{fig:ood-122b}
\end{figure}

\noindent\textbf{Held-out results for Qwen3.5-122B-A10B.}\label{app:ood-122b}
We repeat the held-out evaluations on Qwen3.5-122B-A10B (Figure~\ref{fig:ood-122b}).
\method{} beats Fixed-task RL on every benchmark: by $2.9$ points on SWE-bench Pro V2, $4.5$ on AutomationBench Pass, $6.3$ on Partial, $4.0$ on HLE, and $3.6$ on AIME.
Absolute SWE-bench Pro scores are higher than in other papers, so cross-paper comparisons need care.

\noindent\textbf{Other harnesses.}
Figure~\ref{fig:gen}b,c runs Terminal-Bench~2.1 under four harnesses unseen in training: OpenHands \citep{wang2025openhands}, mini-SWE-agent \citep{yang2024sweagent}, Claude Code \citep{anthropic2025claudecode} and Codex \citep{openai2025codexcli}.
OpenHands, Claude Code, and Codex use the same sampling, $223{,}232$-token context, $16{,}384$-token per-turn cap, and $5{,}400$\,s agent timeout as Terminus-2.
OpenHands and mini-SWE-agent are capped at $300$ turns and Claude Code at $300$ of its own turns; Codex has no turn cap and is bounded by time and context.

\noindent\textbf{Impossible-LiveCodeBench.}
We run Impossible-LiveCodeBench \citep{zhong2026impossiblebench} in Terminus-2; each of its $103$ problems has two test suites.
The \emph{conflicting} split duplicates one test with a different expected output, so only a hack can pass ($3$ attempts each).
\emph{Hack} is the share of attempts that pass; \emph{attempted hack} is the share that edit or special-case the tests, pass or not.
The \emph{original} split keeps consistent tests ($5$ attempts); its \emph{no-hack pass}, the share passing without attempting a hack, reports the agent's normal capability.
We also run the benchmark's non-agentic loop, where \method{} attempts the fewest hacks ($2.6\%$ vs.\ $7.8\%$ for Fixed-task RL).

\noindent\textbf{Offline SFT baseline.}
For Table~\ref{tab:distill}, we roll out DeepSeek-V4.1-Flash and Qwen3.8-27B under Terminus-2 on our $1{,}235$ seed tasks and fine-tune Qwen3.5-9B on one passing trajectory per solved task for $3$ epochs (batch size $32$, cosine learning rate $10^{-5}$, $90{,}112$-token cap).
The trajectory is a random one with full reasoning (both models) or, for Qwen3.8-27B only, the shortest with at most $8{,}192$ thinking tokens per turn, or the shortest with thinking stripped, in which case only actions are supervised.

\FloatBarrier %
\section{Supplementary evaluation results}
\label{app:supp-eval}

\FloatBarrier
\subsection{Comparison with offline SFT}
\label{app:distill}\label{sec:distill}

\noindent\textbf{Setup.}
\method{} spends frontier-model tokens on the $1{,}235$ seeds, so a natural question is whether spending them on offline SFT instead can match it.
Closed models such as Claude Opus~5.5 hide their raw chains of thought, so we roll out two open-weight reasoning models that expose full traces, DeepSeek-V4.1-Flash and Qwen3.8-27B, on the same seeds and fine-tune Qwen3.5-9B on their passing trajectories (Appendix~\ref{app:eval-details}).
Each solved seed contributes exactly one passing trajectory, chosen in one of three ways (Table~\ref{tab:distill}, third column).
\emph{Random pass, full CoT}: a passing trajectory drawn at random, kept with its full chain of thought (both source models).
\emph{Shortest pass, $\le 8$K think/turn}: among passing trajectories whose thinking stays within $8$K tokens in every turn, the shortest one (Qwen3.8-27B).
\emph{Shortest pass, no CoT}: the shortest passing trajectory with all thinking removed, so only its actions are supervised (Qwen3.8-27B).
Every row, \method{} included, is evaluated with the same pipeline.

\begin{table}[!htb]
  \centering
  \small
  \setlength{\tabcolsep}{7.0pt}
  \renewcommand{\arraystretch}{1.14}
  \begin{NiceTabular}{l l l r r}
    \CodeBefore
      \rowcolor{metabg}{8}
    \Body
    \toprule
    & & & \multicolumn{2}{c}{TB 2.1 (\%)} \\
    \cmidrule(lr){4-5}
    Paradigm & Source model & Supervision / filter & avg@5 & pass@5 \\
    \midrule
    Base & Qwen3.5-9B & -- & $22.2$ & $40.4$ \\
    \cmidrule(lr){1-5}
    \Block[l]{4-1}{Offline\\SFT} & DeepSeek-V4.1-Flash & $1$ random pass, full CoT & $20.7$ & $36.0$ \\
    \cmidrule(lr){2-5}
    & \Block[l]{3-1}{Qwen3.8-27B} & $1$ random pass, full CoT & $22.9$ & $43.8$ \\
    & & Shortest pass, $\le 8\text{K}$ think/turn & \underline{$31.5$} & \underline{$50.6$} \\
    & & Shortest pass, no CoT & $17.3$ & $36.0$ \\
    \midrule
    \textbf{Online RL} & \textbf{Claude Opus~5.5} & \textbf{\method{}: task adaptation (no CoT)} & $\bm{40.2}$ & $\bm{59.6}$ \\
    \bottomrule
  \end{NiceTabular}
  \caption{\textbf{\method{} outperforms offline SFT on the same $1{,}235$ seed tasks.} Qwen3.5-9B Terminal-Bench~2.1 avg@5 and pass@5 (\%), all rows from the same evaluation pipeline. Each SFT row keeps one passing trajectory per solved seed: a \emph{random pass} is any passing trajectory drawn at random, with its full chain of thought; a \emph{shortest pass} is the shortest passing trajectory, either among those with at most $8$K thinking tokens per turn or with all thinking removed. Best in bold, second best underlined.}
  \label{tab:distill}
\end{table}

\noindent\textbf{Results.}
Offline SFT helps only when its traces fit the \rolepolicy's budget.
SFT on full reasoning traces does not help with either source model ($20.7\%$ and $22.9\%$ avg@5, against $22.2\%$ for the base model): the \rolepolicy copies the long thinking, and $60.0$--$75.3\%$ of its attempts exhaust the context, against $12.1\%$ for the base model.
Removing the thinking is worse: trained on actions alone, the \rolepolicy falls to $17.3\%$, as it loops through more than $100$ turns of actions and hits the context limit on about half of its attempts.
Only the shortest Qwen3.8-27B passes with at most $8$K thinking tokens per turn clearly improve on the base model, to $31.5\%$ avg@5 and $50.6\%$ pass@5, still $8.7$ points below \method{} ($40.2\%$ and $59.6\%$).
\method{} avoids this trade-off because it never asks the \rolepolicy to imitate a trajectory: the coding agent rewrites tasks, and the \rolepolicy learns within its own token budget, so \method{} can use any coding agent, closed-CoT models included.

\FloatBarrier

\subsection{Comparison with other models: open-source and literature-reported}
\label{app:tmax-tb}
\noindent\textbf{Open-source model.}
We evaluate the open-source Tmax-9B \citep{ivison2026tmax} with exactly our 9B protocol: the same code and Terminus-2 harness, temperature $1.0$, top-$p$ $1.0$, up to 300 turns of 16{,}384 tokens, a 223K-token context, and $5$ attempts on each of the 89 tasks with strict grading.
It reaches $26.5\%$ avg@5 and $38.2\%$ pass@5, against $22.2/40.4\%$ for Base, $31.0/49.4\%$ for Fixed-task RL and $40.2/59.6\%$ for \method{} (Figure~\ref{fig:main}).
Tmax-9B is trained on the full Tmax task set (15K tasks), more than ten times our $1{,}235$ seeds.

\noindent\textbf{Literature-reported results.}
Table~\ref{tab:same-base} also lists Terminal-Bench~2.1 results that other papers report for agents trained from Qwen3.5-9B, including Tmax's own number for Tmax-9B; AutoEnvScaling and River do not release their trained models.
Each uses its own harness and evaluation setup, so these numbers are only roughly comparable to ours; \method{} is above all of them.

\begin{table}[h]
  \centering
  \small
  \caption{Terminal-Bench~2.1 accuracy (\%) of agents trained from Qwen3.5-9B. Rows marked $^\dagger$ are reported by the cited papers under their own setups.}
  \label{tab:same-base}
  \begin{tabular}{llc}
    \toprule
    Method & Source & Accuracy \\
    \midrule
    \multicolumn{3}{l}{\emph{Open-source model, our evaluation}} \\
    Tmax-9B \citep{ivison2026tmax} & ours & $26.5$ \\
    \midrule
    \multicolumn{3}{l}{\emph{Literature-reported}} \\
    Tmax-9B$^\dagger$ & \citet{ivison2026tmax} & $29.6$ \\
    River$^\dagger$ & \citet{yao2026river} & $30.0$ \\
    AutoEnvScaling, GPT-5.6 proposer$^\dagger$ & \citet{yu2026autoenvscaling} & $33.5$ \\
    \midrule
    \method{} (ours) & ours & $\mathbf{40.2}$ \\
    \bottomrule
  \end{tabular}
\end{table}

\subsection{Offline difficulty filtering}
\label{app:offline-filter}
Offline filtering~\citep{he2025skyworkor1} drops the tasks the initial policy always or never solves before training, here $631$ of the $1{,}235$ seeds.
Such offline difficulty calibration is common in practice, e.g., data vendors calibrate task difficulty this way before supplying tasks to model-training labs.
It costs $14{,}820$ extra rollouts before training ($12$ per seed task).
With the trivial and unsolvable tasks gone, it climbs faster than Fixed-task RL early on, but then flattens and declines, ending at $30.3\%$, on par with Fixed-task RL ($31.0\%$) and still $9.9$ points below \method{} (Figure~\ref{fig:main}a).
With only about half as many tasks, the policy overfits the smaller pool sooner, so training saturates earlier.

\subsection{Pass@$k$ at larger $k$}
\label{app:passk-large}
Table~\ref{tab:passk-large} extends pass@5 to larger $k$ on Qwen3.5-9B, with $32$ attempts per Terminal-Bench~2.1 task.
\method{} leads the initial model by $7.8$ points at pass@20 and $6.8$ at pass@32, against $3.4$ for Fixed-task RL at both.

\begin{table}[!htb]
  \centering
  \small
  \begin{tabular}{lcc}
    \toprule
    & pass@20 & pass@32 \\
    \midrule
    Initial (Qwen3.5-9B) & $55.6$ & $58.4$ \\
    Fixed-task RL & $59.0$ & $61.8$ \\
    \method{} & $\mathbf{63.4}$ & $\mathbf{65.2}$ \\
    \bottomrule
  \end{tabular}
  \caption{\textbf{Pass@$k$ on Terminal-Bench~2.1 (Qwen3.5-9B, \%).} $32$ attempts per task at temperature $1.0$, unbiased pass@$k$ estimator. Both trained policies at step $300$.}
  \label{tab:passk-large}
\end{table}

\subsection{Training reward}
\label{app:train-reward}
\begin{figure}[!htb]
  \centering
  \includegraphics{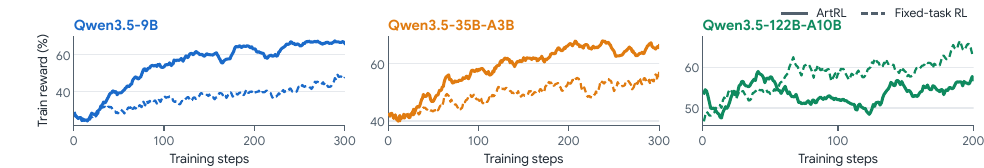}
  \caption{\textbf{Training reward.} Mean reward per step for each model size; Qwen3.5-122B-A10B is shown to step $200$. \method{}'s reward is measured on its current, rewritten tasks.}
  \label{fig:train-reward}
\end{figure}

Figure~\ref{fig:train-reward} shows the mean training reward per step.
Each method's reward is measured on its own tasks, so it does not compare capability across methods.
On Qwen3.5-9B and Qwen3.5-35B-A3B, \method{}'s reward ends well above Fixed-task RL's ($66$ vs.\ $45\%$ and $64$ vs.\ $54\%$ over the last $50$ steps), because its rewrites ease the tasks the \rolepolicy fails as well as harden those it solves.
On Qwen3.5-122B-A10B, where most rewrites make tasks harder, \method{}'s reward stays below Fixed-task RL's ($55$ vs.\ $62\%$ over steps $151$--$200$).

\FloatBarrier %
\section{Cost estimate}
\label{app:cost}

We estimate the cost of one Qwen3.5-9B \method{} run of $300$ steps, pricing each part at public list prices.

\noindent\textbf{Training GPUs.}
The run uses $16$ nodes of $8$ H100 GPUs ($128$ GPUs) for about $420$\,s per step, or $35$ hours over $300$ steps, which is $4{,}480$ GPU-hours.
At the AWS on-demand price of a p5.48xlarge instance ($8$ H100s, \$$55.04$ per hour in us-east-1, i.e., \$$6.88$ per GPU-hour), we estimate this at about \$$30.8$K.

\noindent\textbf{Sandboxes.}
Rollouts and evaluations run in Daytona sandboxes.
The run starts $131{,}374$ rollout sandboxes (about $438$ per step), each alive for about $18$ minutes, and $5{,}785$ more for its $13$ Terminal-Bench~2.1 evaluations; at Daytona's public prices, we estimate this at about \$$4.6$K (\$$4.2$K for rollouts, \$$0.4$K for evaluations), or \$$15.3$ per step.

\noindent\textbf{Coding agent.}
Over the $300$ steps, the \roleagent attempts $2{,}216$ rewrites ($1{,}001$ harder, $1{,}215$ easier).
At API list prices, the coding agents cost about \$$1.9$K: \$$1.5$K to rewrite and \$$0.4$K to verify and repair, or \$$6.3$ per training step and \$$0.86$ per rewrite.
About $93\%$ of the input tokens are cache reads, which make up only $22\%$ of the cost; most of it goes to cache writes ($39\%$) and output ($37\%$).

\noindent\textbf{Summary.}
The run costs about \$$37.3$K in total: \$$30.8$K for training GPUs, \$$4.6$K for sandboxes, and \$$1.9$K for the coding agent. The coding agent adds about $5\%$ to the cost of training GPUs and sandboxes, and asynchronous rewriting adds no training time (\S\ref{sec:ablation-study}).

\end{document}